\PassOptionsToPackage{unicode}{hyperref}
\PassOptionsToPackage{hyphens}{url}
\PassOptionsToPackage{dvipsnames,svgnames,x11names}{xcolor}
\documentclass[letterpaper,12pt]{article}

\usepackage{amsmath,amssymb,amsthm,mathtools}
\usepackage{iftex}
\ifPDFTeX
  \usepackage{bm}
  \usepackage[T1]{fontenc}
  \usepackage[utf8]{inputenc}
  \usepackage{textcomp}
\else
  \usepackage[bold-style=TeX]{unicode-math}
  \newcommand{\bm}{\symbf}
  \AtBeginDocument{}
  \defaultfontfeatures{Scale=MatchLowercase}
  \defaultfontfeatures[\rmfamily]{Ligatures=TeX,Scale=1}
\fi
\usepackage{lmodern}
\IfFileExists{upquote.sty}{\usepackage{upquote}}{}
\IfFileExists{microtype.sty}{%
  \usepackage[]{microtype}
  \UseMicrotypeSet[protrusion]{basicmath}
}{}
\makeatletter
\@ifundefined{KOMAClassName}{%
  \IfFileExists{parskip.sty}{%
    \usepackage{parskip}
  }{%
    \setlength{\parindent}{0pt}
    \setlength{\parskip}{6pt plus 2pt minus 1pt}}
}{%
  \KOMAoptions{parskip=half}}
\makeatother
\usepackage{xcolor}
\usepackage{longtable,booktabs,array,tabularx,multirow}
\usepackage{calc}
\usepackage{etoolbox}
\makeatletter
\patchcmd\longtable{\par}{\if@noskipsec\mbox{}\fi\par}{}{}
\makeatother
\IfFileExists{footnotehyper.sty}{\usepackage{footnotehyper}}{\usepackage{footnote}}
\makesavenoteenv{longtable}
\usepackage{graphicx}
\makeatletter
\def\maxwidth{\ifdim\Gin@nat@width>\linewidth\linewidth\else\Gin@nat@width\fi}
\def\maxheight{\ifdim\Gin@nat@height>\textheight\textheight\else\Gin@nat@height\fi}
\makeatother
\setkeys{Gin}{width=\maxwidth,height=\maxheight,keepaspectratio}
\makeatletter
\def\fps@figure{htbp}
\def\fps@table{htbp}
\makeatother

\usepackage{caption}
\usepackage{subcaption}
\usepackage{float}
\usepackage{algorithm}
\usepackage{algpseudocode}

\ifLuaTeX
  \usepackage{selnolig}
\fi
\usepackage[]{natbib}
\usepackage{bookmark}
\IfFileExists{xurl.sty}{\usepackage{xurl}}{}
\hypersetup{
  pdftitle={Attention: Demystifying the Foundations of Transformers for Statisticians and Data Scientists},
  pdfauthor={},
  pdfkeywords={Language models; Attention mechanism; Neural networks; AI},
  colorlinks=true,
  linkcolor={blue},
  filecolor={Maroon},
  citecolor={Blue},
  urlcolor={Blue}
}

\theoremstyle{definition}
\newtheorem{definition}{Definition}[section]

\newcommand{\R}{\mathbb{R}}
\newcommand{\E}{\mathbb{E}}
\newcommand{\Ind}{\mathbb{I}}
\newcommand{\KL}{\mathrm{KL}}
\newcommand{\att}{\mathsf{att}}
\newcommand{\satt}{\mathsf{satt}}
\newcommand{\catt}{\mathsf{catt}}
\newcommand{\NN}{\mathsf{NN}}
\newcommand{\LN}{\mathsf{LN}}
\newcommand{\Enc}{\mathsf{Enc}}
\newcommand{\Dec}{\mathsf{Dec}}
\newcommand{\EncDec}{\mathsf{EncDec}}
\newcommand{\pos}{\mathsf{pos}}
\newcommand{\smax}{\mathsf{softmax}}
\newcommand{\smaxrow}{\mathsf{softmax}_{\mathrm{row}}}
\newcommand{\BOS}{\textup{\textsc{bos}}}
\newcommand{\EOS}{\textup{\textsc{eos}}}
\newcommand{\PAD}{\textup{\textsc{pad}}}
\newcommand{\MASK}{\textup{\textsc{mask}}}
\newcommand{\Mc}{\mathbf{M}^{\mathrm{c}}}
\newcommand{\Bpre}{\mathsf{B}_{\mathrm{pre}}}

\newcommand{\anon}{1}

\begin{document}

\def\spacingset#1{\renewcommand{\baselinestretch}{#1}\small\normalsize}
\spacingset{1}


\if1\anon
{
  \hypersetup{pdfauthor={Edric Tam and Barbara E. Engelhardt}}
  \title{\bf Attention: Demystifying the Foundations of Transformers for Statisticians and Data Scientists}
  \author{
    Edric Tam\thanks{Corresponding Author.} \\
    Department of Biomedical Data Science, Stanford University
    \and
    Barbara E. Engelhardt\footnotemark[1] \\
    Department of Biomedical Data Science, Stanford University
  }
  \date{}
  \maketitle
} \fi

\if0\anon
{
  \bigskip
  \bigskip
  \bigskip
  \begin{center}
    {\LARGE\bf Attention: Demystifying the Foundations of Transformers for Statisticians and Data Scientists}
  \end{center}
  \medskip
} \fi

\bigskip
\begin{abstract}
In statistics and data science, we often need to model complex dependencies among observations. When large quantities of data are available, the attention mechanism and transformers from the artificial intelligence literature provide flexible and scalable ways to capture these dependencies. Transformer architectures continue to evolve rapidly across numerous variants in the literature and software codebases, which can make them less accessible. We review and specify a basic transformer in plain mathematical language that focus on its core, defining operations. We separate the transformer into three maps in our exposition: an input embedding, an embedding transformation, and an output emission. This makes it straightforward to adapt the basic transformer to different data modalities and application settings. We review single- and multi-head attention and describe encoder-only, decoder-only, and encoder-decoder transformer architectures. Along the way, we note common variations used in practice. We review connections between training transformers and maximum likelihood estimation. We highlight connections between transformers and statistical modeling. We discuss ongoing directions where statisticians and data scientists can contribute to this literature.
\end{abstract}

\noindent%
\vfill

\newpage
\spacingset{1.8} 

\section{Introduction}\label{sec:intro}
An important task in statistics and data science is to model sequences or collections of observations that exhibit complex dependencies. In analyzing natural language data, for example, the meaning of a word can depend on its surrounding words. Similarly, in image analysis, the interpretation of a patch of pixels can depend on distant regions of the image. When large quantities of such data are available, transformers \citep{vaswani2017attention} provide an effective and scalable way to capture these dependencies. The core operation underlying the transformer is \emph{attention} \citep{bahdanau2015neural}, which aggregates information across observations through weighted averages whose weights depend on learned similarities between observations. Although originally introduced for text, transformers now power not only large language models \citep{devlin2019bert,radford2019language,brown2020language} but also widely used models for images \citep{dosovitskiy2021image}, biological sequences \citep{jumper2021highly,rives2021biological}, and other modalities of data.

Despite the popularity and importance of transformer models, their mathematical and statistical formulations are often obscured. On one hand, existing descriptions of transformer architectures often puts emphasis on pseudo-code and diagrams rather than mathematical specifications. On the other hand, the literature and software repositories contain numerous variants of contemporary transformer models, with a wide range of different implementation details that continue to evolve rapidly. This makes the transformer model less accessible to newcomers in the field. In deep learning theory, researchers avoid similar difficulties by working with a reference model. Although many feedforward neural network designs exist, the multilayer perceptron with rectified linear unit (ReLU) activations is the standard model used for exposition and mathematical study \citep{goodfellow2016deep,schmidthieber2020nonparametric,fan2021selective}.

We take the same approach to transformers by specifying a basic transformer in plain mathematical language. Rather than relying purely on diagrams or trying to capture specific features in the latest software implementation, we focus on writing down each core building block of the transformer as an explicit function with a stated input space, output space, and parameter set. Our main focus is on how embeddings are transformed, which forms the core of any transformer model. We review how the attention mechanism is combined with ReLU feedforward neural networks, layer normalization, and residual connections to form transformer blocks. We then discuss how these blocks are composed under different masking rules to form encoder-only, decoder-only, and encoder-decoder transformer architectures. Along the way, we note a few common variations used in practice. We then review how training and sequential generation in transformers relate to maximum likelihood estimation. We selectively highlight how attention and transformers connect to statistical topics such as nonparametric kernel smoothing and selection compared with multilayer perceptrons.

\begin{figure}[htbp]
  \centering
  \includegraphics[width=\textwidth]{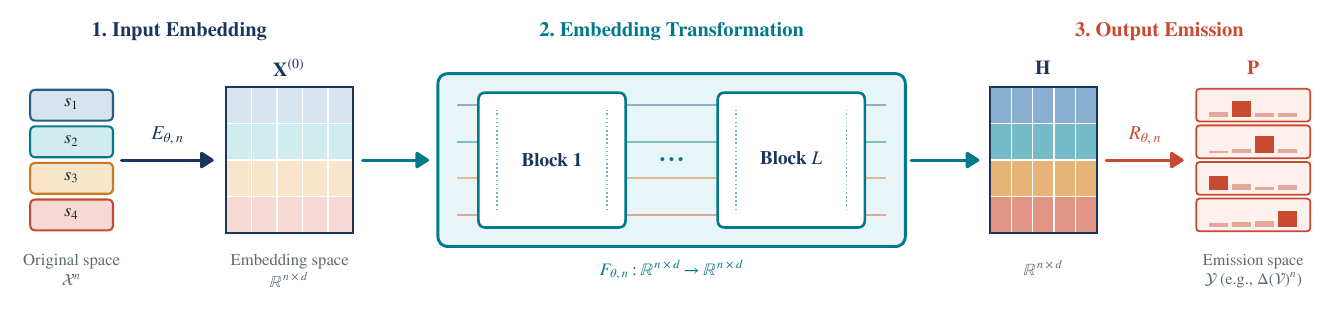}
  \caption{\label{fig:three_components}Three-part structure of a basic transformer. (1)~The input embedding $E_{\theta,n}$ maps $n$ observations from the original space $\mathcal{X}^n$ into the embedding space $\R^{n \times d}$. (2)~The embedding transformation $F_{\theta,n}$ updates all $n$ embedding vectors in parallel through a composition of $L$ transformer blocks. (3)~The output emission map $R_{\theta,n}$ maps the transformed embeddings $\mathbf{H}$ into the emission space $\mathcal{Y}$ (illustrated here by categorical distributions $\mathbf{P} \in \Delta(\mathcal{V})^n$).}
\end{figure}

A core feature of our treatment is that we separate the basic transformer architecture into three maps (Figure~\ref{fig:three_components}):
\begin{equation}\label{eq:pipeline}
  \underbrace{\mathcal{X}^n}_{\substack{\text{Original}\\\text{space}}}
  \xrightarrow{\;\; E_{\theta,n} \;\;}
  \underbrace{\R^{n \times d}}_{\substack{\text{Embedding}\\\text{space}}}
  \xrightarrow{\;\; F_{\theta,n} \;\;}
  \underbrace{\R^{n \times d}}_{\substack{\text{Transformed}\\\text{embeddings}}}
  \xrightarrow{\;\; R_{\theta,n} \;\;}
  \underbrace{\mathcal{Y}}_{\substack{\text{Emission}\\\text{space}}}\!.
\end{equation}
Here $n$ is the number of input observations, $\mathcal{X}$ the sample space for observations, $d$ the embedding dimension, and $\mathcal{Y}$ the output emission space for the task. The vector $\theta \in \Omega = \R^{|\theta|}$ collects all learnable parameters, where $|\theta|$ denotes the total number of scalar parameters. First, the \emph{input embedding} $E_{\theta,n}$ maps $n$ raw observations (such as discrete text units called \emph{tokens}, image patches, or tabular variables) into an $n \times d$ matrix of initial vectors, adding positional information when order matters. Second, the \emph{embedding transformation} $F_{\theta,n}$ updates all $n$ embedding vectors in parallel through a composition of $L$ transformer blocks. These blocks ``attend'' across different positions to share information. Third, the \emph{output emission} map $R_{\theta,n}$ projects the final representations into $\mathcal{Y}$. Here, depending on the task at hand, $\mathcal{Y}$ can correspond to different types of objects, a common example being next-token probability distributions. By separating these three maps, we can maintain the core embedding transformation $F_{\theta,n}$ and see directly how changing $E_{\theta,n}$ and $R_{\theta,n}$ adapts the transformer to text, images, and other modalities.


Taken together, our goal is to provide a self-contained specification of a basic transformer that statisticians and data scientists can read, adapt, and analyze without sorting through rapidly changing implementation details. By pairing this mathematical formulation with connections to maximum likelihood estimation and classical statistical models, we aim to lower the barrier to methodological and theoretical work in this area. To place our treatment in context, we first review the development of attention models and related expositions in the machine learning and statistical literature.

\subsection{Related Work}\label{sec:related}

Attention grew out of neural \emph{sequence-to-sequence} models, which map an input sequence to an output sequence in tasks such as machine translation. Early recurrent encoder-decoder models \citep{cho2014learning,sutskever2014sequence} relied on gated recurrent networks such as long short-term memory (LSTM) networks \citep{hochreiter1997long}. These models compress entire source sequences of arbitrary length into a single fixed-dimensional vector before decoding, which makes handling long-range dependencies challenging. To avoid this bottleneck, \citet{bahdanau2015neural} and \citet{luong2015effective} used attention to form weighted averages over hidden states at each step. \citet{vaswani2017attention} went further by removing recurrence altogether and relying solely on attention to pass information across positions. Subsequent work specialized their encoder-decoder architecture into bidirectional encoders such as BERT \citep{devlin2019bert} and autoregressive decoders such as the GPT family \citep{radford2018improving,radford2019language,brown2020language}. Researchers have also adapted the same architecture to images \citep{dosovitskiy2021image}, time series \citep{nie2023time}, and other modalities of data.

There are several expositions in the literature that describe the transformer from a machine learning or natural language processing perspective. \citet{phuong2022formal} present formal algorithms with pseudocode for transformer operations. \citet{turner2023introduction} gives a concise mathematical description of transformers. \citet{xiao2023introduction} offers a book length tutorial from a natural language processing perspective. \citet{elhage2021mathematical} describe how projection matrices compose across layers in small networks. Recent textbooks have devoted chapters to covering the transformer architecture \citep{prince2023understanding,zhang2023dive,bishop2024deep,jurafsky2025speech}. For a statistical audience, \citet{ji2026overview} provide a broad overview of large language models and statistical problems in their deployment. Our review, on the other hand, focuses on specifying a self-contained, basic, reference transformer as a complete mathematical map from inputs to outputs. In particular, we separate the embedding transformation from the input embedding and the output emission. Because the input and output maps can be swapped out across data modalities and applications while maintaining the core embedding transformation, this reference model provides a unified starting point for understanding and studying general transformers.

There is also a growing mathematical and statistical literature analyzing specific properties of attention and transformers. \citet{yun2020transformers} study universal approximation of sequence-to-sequence functions. Complementary statistical analyses derive nonparametric estimation rates for transformer classifiers and sequence-to-sequence regression \citep{gurevych2022rate,takakura2023approximation}. \citet{lai2024attention} studies how attention with ReLU activations is  related to multivariate cubic splines. \citet{geshkovski2025mathematical} model deep self-attention on the unit sphere as an interacting particle system in continuous time to analyze how token representations cluster across depth. From a statistical modeling angle, \citet{tsai2019transformer} and \citet{choromanski2021rethinking} view attention from the angle of kernel methods, while \citet{wibisono2025exponential} extend attention with general exponential-family distributions. A related line of research studies how trained transformers perform in-context regression and implicit Bayesian inference in a single evaluation of the fitted function \citep{xie2022explanation,garg2022what,vonoswald2023transformers,bai2023transformers}. Our article complements these specialized studies in the spirit of earlier statistical reviews of machine learning methods \citep{blei2017variational,fan2021selective}. We provide an accessible yet precise mathematical specification of a basic, reference transformer model throughout the paper and highlight its connections with likelihood estimation and statistics.

\paragraph*{Organization of This Paper.}
In Section~\ref{sec:attention}, we review the attention mechanism, progressing from single-head self-attention (including masking) to multi-head self-attention and cross-attention. In Section~\ref{sec:architecture}, we combine attention with feedforward neural networks, layer normalization, and residual connections to specify the basic transformer and its encoder-only, decoder-only, and encoder-decoder architectures. There we also note common architectural variations and discuss how changing the input embedding and output emission adapts the model to other data modalities. In Section~\ref{sec:training}, we connect autoregressive training to maximum likelihood estimation, contrast supervised and masked training objectives, and review sequential generation. In Section~\ref{sec:perspectives}, we selectively review two statistical perspectives on attention and transformers: nonparametric kernel smoothing and selection compared with multilayer perceptrons. We conclude in Section~\ref{sec:discussion} with practical trade-offs and open directions for statistical research. Supplementary Material Sections~\ref{supp:notation} to~\ref{supp:selection_proof} contain a summary notation table, background on neural network optimization, details on tokenization and positional encodings, parameter counts and computational cost, a worked numerical example of the basic transformer, and derivations for the selection comparison.

\paragraph*{Notation.}
Throughout the paper, our notation separates learnable parameters from data and intermediate quantities. Learnable weight matrices are written with bold capital $\bm{\Theta}$ and subscripts indicating their role (such as $\bm{\Theta}_{\mathrm{q}}, \bm{\Theta}_{\mathrm{k}}, \bm{\Theta}_{\mathrm{v}}$). Learnable parameter vectors include the normalization gain and shift $\bm{\gamma}, \bm{\beta}$, the bias vectors $\bm{\alpha}_1, \bm{\alpha}_2$, and the position vectors $\pos(i)$ when learned, while $\theta \in \Omega$ collects all learnable parameters. Observed data and intermediate quantities are written with Latin letters, apart from standard statistical symbols such as the output scores $\bm{\Lambda}$ (the logits of Subsection~\ref{sec:families}), a natural parameter $\bm{\eta}$, and row variance $\widehat{\sigma}^2$. Following the usual statistical convention for data matrices, we write $\mathbf{X} \in \R^{n \times d}$ to store one observation per row, where $n$ is the number of observations within a single sequence or collection (distinct from the number of training sequences $n_{\mathrm{seq}}$ in a dataset). Vectors in $\R^d$ are column vectors, so row $i$ of $\mathbf{X}$ is $\mathbf{x}_i^\top \in \R^{1 \times d}$. For any matrix $\mathbf{B}$, we write $[\mathbf{B}]_{i,v}$ for entry $(i,v)$ and $[\mathbf{B}]_{i,:}$ for row $i$. Superscripts index blocks $\ell \in [L]$, heads $h \in [H]$, or training sequences $r \in [n_{\mathrm{seq}}]$, where $[m] = \{1, \dots, m\}$. We write $\mathbf{1}_d \in \R^d$ for the vector of ones, $\Delta_m = \{\mathbf{w} \in [0,1]^m : \sum_{j=1}^m w_j = 1\}$ for the probability simplex on $m$ categories, and $\Delta(\mathcal{V})$ for the set of probability distributions over a finite vocabulary $\mathcal{V}$. Supplementary Material Section~\ref{supp:notation} contains a summary table of the main notation.

\section{The Attention Mechanism}\label{sec:attention}
We now review the attention mechanism, which is the core operation inside the embedding transformation $F_{\theta,n}$ in Figure~\ref{fig:three_components}. Recall from Section~\ref{sec:intro} that the input embedding maps $n$ observations (such as $n$ words in a sentence) into $n$ initial representation vectors $\mathbf{x}_1, \dots, \mathbf{x}_n \in \R^d$, stacked as the rows of $\mathbf{X} \in \R^{n \times d}$. We take $\mathbf{x}_1, \dots, \mathbf{x}_n$ as given for now and discuss input embedding maps for text and other data types in Section~\ref{sec:architecture}. At this stage, each vector $\mathbf{x}_i$ represents only observation $i$. To capture dependencies, we want to compute an updated vector for each observation $i$ that incorporates relevant information from the other observations. In sequence and language modeling, the surrounding or preceding observations available to inform observation $i$ are called its \emph{context}.

At a high level, an attention mechanism updates each observation's representation by taking a weighted average across the $n$ observations, with weights determined from the data. Consider a short sentence such as ``the cup fell and it broke.'' What ``it'' refers to depends much more on ``cup'' and ``broke'' than on ``the'' or ``and.'' Rather than applying fixed weights across positions, attention computes the weights from the current representation vectors so that observation $i$ places more weight on relevant context observations and less weight on irrelevant ones. A similar interpretation has been made in \citet[Chapter~12]{bishop2024deep}

Before formally specifying the attention mechanism, we outline its components. First, each input vector $\mathbf{x}_i \in \R^d$ is linearly mapped into three vectors, namely the query, key, and value vectors, that separate the roles an observation plays in the weighted average. Intuitively, a \emph{query} represents what observation $i$ looks for, a \emph{key} represents what observation $i$ offers for matching, and a \emph{value} holds the content observation $i$ contributes to the average. Then, for a given observation $i$, the attention mechanism scores $i$'s compatibility with each observation by computing a scaled inner product between $i$'s query vector and the key vectors of all $n$ observations. A softmax function is applied to normalize these scores, which can then be used to form weighted averages of the observations' value vectors. Multiple of these ``single-head'' attention mechanisms can be run in parallel to form a \emph{multi-head attention} operation, which allows for multiple such relationships to be captured in parallel.

We first describe these components for a single sequence of $n$ observations (\emph{self-attention}), and then extend the same formula to pairs of sequences (\emph{cross-attention}). We also describe \emph{masking}, which sets selected weights to zero when observations in certain positions should be excluded from the context.

\subsection{Single-Head Self-Attention}\label{sec:sdp}

Consider a matrix $\mathbf{X} \in \R^{n \times d}$ whose $i$-th row $\mathbf{x}_i^\top \in \R^{1 \times d}$ holds the current representation of observation $i \in [n]$. A single attention operation, called an \emph{attention head}, begins by multiplying $\mathbf{X}$ on the right by three learnable weight matrices $\bm{\Theta}_{\mathrm{q}}, \bm{\Theta}_{\mathrm{k}} \in \R^{d \times d_{\mathrm{k}}}$ and $\bm{\Theta}_{\mathrm{v}} \in \R^{d \times d_{\mathrm{v}}}$:
\begin{equation}\label{eq:qkv_proj}
  \mathbf{Q} = \mathbf{X}\bm{\Theta}_{\mathrm{q}} \in \R^{n \times d_{\mathrm{k}}},
  \qquad
  \mathbf{K} = \mathbf{X}\bm{\Theta}_{\mathrm{k}} \in \R^{n \times d_{\mathrm{k}}},
  \qquad
  \mathbf{V} = \mathbf{X}\bm{\Theta}_{\mathrm{v}} \in \R^{n \times d_{\mathrm{v}}}.
\end{equation}
Row $i$ of $\mathbf{Q}$, $\mathbf{K}$, and $\mathbf{V}$ is $\mathbf{q}_i^\top$, $\mathbf{k}_i^\top$, and $\mathbf{v}_i^\top$, where $\mathbf{q}_i, \mathbf{k}_i \in \R^{d_{\mathrm{k}}}$ and $\mathbf{v}_i \in \R^{d_{\mathrm{v}}}$ are the query, key, and value vectors for observation $i$. Queries and keys share the same dimension $d_{\mathrm{k}}$ so that we can take their inner products, whereas values have dimension $d_{\mathrm{v}}$ (in practice one usually sets $d_{\mathrm{v}} = d_{\mathrm{k}}$). Because keys and values are defined by separate projection matrices, the features used to judge compatibility ($\mathbf{k}_j$) are different from the features that are averaged ($\mathbf{v}_j$).

To measure how compatible observation $i$ is with observation $j$, the attention head computes the inner product $\mathbf{q}_i^\top \mathbf{k}_j$ and divides it by $\sqrt{d_{\mathrm{k}}}$ \citep{vaswani2017attention}. This gives the scaled score $s_{ij} = \mathbf{q}_i^\top \mathbf{k}_j / \sqrt{d_{\mathrm{k}}}$, which is collected across all pairs in the score matrix $\mathbf{S} = \mathbf{Q}\mathbf{K}^\top / \sqrt{d_{\mathrm{k}}} \in \R^{n \times n}$. Since the scores $s_{i1}, \dots, s_{in}$ can be positive or negative and do not sum to one, we convert them into normalized weights with the \emph{softmax} function. For any integer $m \ge 1$ and vector $\mathbf{f} = (f_1, \dots, f_m)^\top \in \R^m$, the map $\smax : \R^m \to \Delta_m$ is defined by
\[
  \smax(\mathbf{f})_j = \frac{\exp(f_j)}{\sum_{r=1}^m \exp(f_r)},
  \qquad j \in [m].
\]
Because $\mathbf{q}_i^\top \mathbf{k}_j$ is the sum of $d_{\mathrm{k}}$ coordinates, its magnitude tends to grow with the dimension $d_{\mathrm{k}}$. The $1/\sqrt{d_{\mathrm{k}}}$ factor keeps the scores on a moderate numerical scale and helps stabilize gradients during optimization \citep{vaswani2017attention}. We write $\smaxrow(\cdot)$ for the function that applies $\smax$ row-wise to a matrix. When observation $i$ is allowed to attend to all $n$ observations, applying $\smax$ to row $i$ of $\mathbf{S}$ yields weights $(a_{i1}, \dots, a_{in}) \in \Delta_n$ for the weighted average $\mathbf{z}_i = \sum_{j=1}^n a_{ij}\mathbf{v}_j$.

In several settings, however, certain positions $j$ must be excluded from observation $i$'s weighted average. When we model a sequence from left to right to predict the next observation at each step, observation $i$ may depend only on past and current observations $1, \dots, i$, and never on future observations $j > i$. Similarly, when sequences of unequal lengths are stored in a shared array by appending placeholder symbols at the end, real observations should assign zero weight to those placeholder positions. To cover both unrestricted and restricted settings with a single matrix expression, we add a \emph{mask matrix} $\mathbf{M} \in \{0, -\infty\}^{n \times n}$ to $\mathbf{S}$ before applying rowwise softmax, under the convention $\exp(-\infty) = 0$. Entries with $M_{ij} = 0$ leave the score $s_{ij}$ unchanged. Entries with $M_{ij} = -\infty$ set $\exp(s_{ij} + M_{ij}) = 0$, which forces $a_{ij} = 0$ and renormalizes the remaining weights in row $i$ to sum to one. With this convention, $\smax$ extends to vectors with entries in $\R \cup \{-\infty\}$ that have at least one finite entry, and we assume that every row of $\mathbf{M}$ contains at least one zero.

\begin{definition}[Scaled Dot-Product Attention]\label{def:sdp_attn}
Let $\mathbf{Q}, \mathbf{K} \in \R^{n \times d_{\mathrm{k}}}$ and $\mathbf{V} \in \R^{n \times d_{\mathrm{v}}}$, and let $\mathbf{M} \in \{0, -\infty\}^{n \times n}$ be a mask matrix such that every row $i \in [n]$ has at least one unmasked index in $\mathcal{J}_i = \{j \in [n] : M_{ij} = 0\}$. \emph{Scaled dot-product attention} $\att_{\mathbf{M}} : \R^{n \times d_{\mathrm{k}}} \times \R^{n \times d_{\mathrm{k}}} \times \R^{n \times d_{\mathrm{v}}} \to \R^{n \times d_{\mathrm{v}}}$ is the map defined by
\begin{equation}\label{eq:sdp_attn}
  \mathbf{S} = \frac{\mathbf{Q}\mathbf{K}^\top}{\sqrt{d_{\mathrm{k}}}},
  \qquad
  \mathbf{A} = \smaxrow(\mathbf{S} + \mathbf{M}),
  \qquad
  \att_{\mathbf{M}}(\mathbf{Q}, \mathbf{K}, \mathbf{V}) = \mathbf{A}\mathbf{V}.
\end{equation}
\end{definition}

Notice that $\att_{\mathbf{M}}$ itself contains no learnable parameters: it maps any given query, key, and value matrices $(\mathbf{Q}, \mathbf{K}, \mathbf{V})$ to weighted averages of the rows of $\mathbf{V}$. Under \eqref{eq:sdp_attn}, row $i$ of $\mathbf{Z} = \att_{\mathbf{M}}(\mathbf{Q}, \mathbf{K}, \mathbf{V})$ is $\mathbf{z}_i^\top$, where $\mathbf{z}_i = \sum_{j \in \mathcal{J}_i} a_{ij}\mathbf{v}_j$ averages over the unmasked index set $\mathcal{J}_i$ with weights $a_{ij} = \exp(s_{ij}) / \sum_{r \in \mathcal{J}_i} \exp(s_{ir})$ for $j \in \mathcal{J}_i$ and $a_{ij} = 0$ otherwise. 

There are three choices of $\mathbf{M}$ that are standard in practice:
\begin{enumerate}
  \item \emph{Unmasked (bidirectional)}: $\mathbf{M} = \mathbf{0}_{n \times n}$, so $\mathcal{J}_i = [n]$ and every observation attends to all $n$ positions.
  \item \emph{Causal (autoregressive)}: when modeling a sequence so each observation is predicted from preceding ones (\emph{autoregressive} modeling), the causal mask $\Mc \in \{0, -\infty\}^{n \times n}$ has entries $M^{\mathrm{c}}_{ij} = 0$ for $j \le i$ and $M^{\mathrm{c}}_{ij} = -\infty$ for $j > i$, so position $i$ attends only to positions $1, \dots, i$. Here \emph{causal} refers only to sequential ordering (i.e. position $i$ cannot depend on later positions), not to causal effects or interventions.
  \item \emph{Padding mask}: when sequences of unequal lengths are padded on the right to a common length $n'$ so that several sequences can be processed together (a \emph{batch}), we set $M_{ij} = -\infty$ for padded columns $j > n$ of a sequence of true length $n < n'$. See Supplementary Material Section~\ref{supp:tokens_pos} for more details.
\end{enumerate}

\begin{figure}[htbp]
  \centering
  \includegraphics[width=\textwidth]{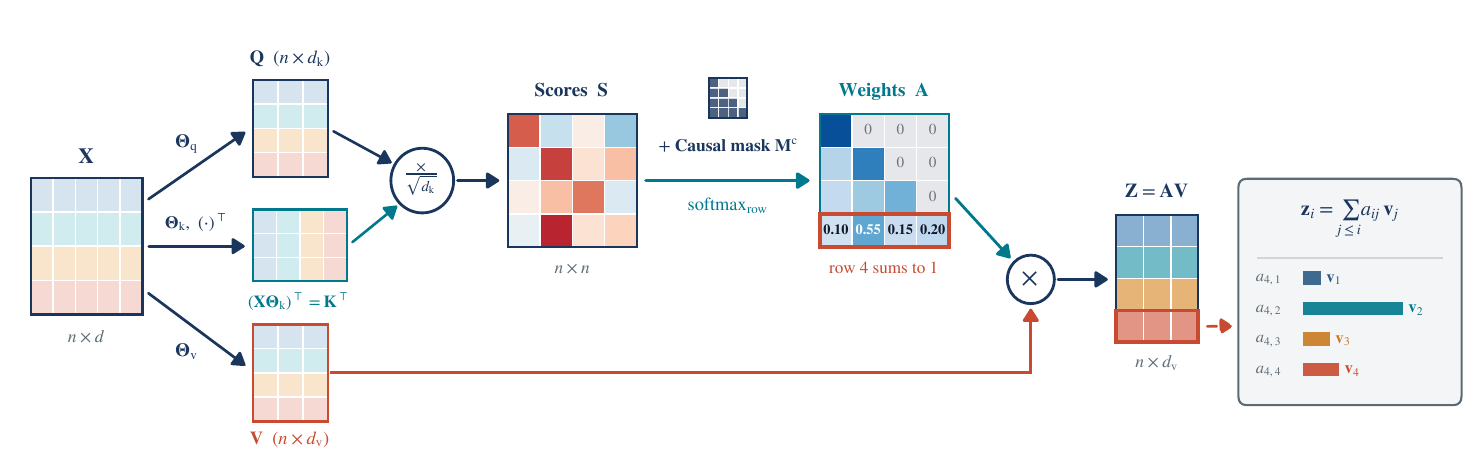}
  \caption{\label{fig:sdp_attn}Single-head causal self-attention on $n = 4$ observations. Input representations $\mathbf{X} \in \R^{n \times d}$ project via $\bm{\Theta}_{\mathrm{q}}, \bm{\Theta}_{\mathrm{k}}, \bm{\Theta}_{\mathrm{v}}$ into $\mathbf{Q}, \mathbf{K}, \mathbf{V}$. Scaled inner products form the score matrix $\mathbf{S}$, and rowwise softmax of $\mathbf{S} + \Mc$ produces the weight matrix $\mathbf{A}$ (highlighted at row $i=4$). Multiplication by $\mathbf{V}$ forms $\mathbf{Z} = \mathbf{A}\mathbf{V}$, where row $i$ is $\mathbf{z}_i^\top$ with $\mathbf{z}_i = \sum_{j \le i} a_{ij}\mathbf{v}_j$.}
\end{figure}

When we combine the linear projections \eqref{eq:qkv_proj} on a single input matrix $\mathbf{X} \in \R^{n \times d}$ with $\att_{\mathbf{M}}$, we obtain the parameterized \emph{single-head self-attention} operation, illustrated under the causal mask $\Mc$ in Figure~\ref{fig:sdp_attn}.

\begin{definition}[Single-Head Self-Attention]\label{def:single_head_self}
Given an input representation matrix $\mathbf{X} \in \R^{n \times d}$, learnable projection matrices $\bm{\Theta}_{\mathrm{q}}, \bm{\Theta}_{\mathrm{k}} \in \R^{d \times d_{\mathrm{k}}}$ and $\bm{\Theta}_{\mathrm{v}} \in \R^{d \times d_{\mathrm{v}}}$, and a mask $\mathbf{M} \in \{0, -\infty\}^{n \times n}$, \emph{single-head self-attention} maps $\mathbf{X}$ to
\[
  \att_{\mathbf{M}}\!\bigl(\mathbf{X}\bm{\Theta}_{\mathrm{q}},\; \mathbf{X}\bm{\Theta}_{\mathrm{k}},\; \mathbf{X}\bm{\Theta}_{\mathrm{v}}\bigr) \in \R^{n \times d_{\mathrm{v}}}.
\]
\end{definition}

Note that scaled dot-product attention (Definition~\ref{def:sdp_attn}) acts on the matrices $(\mathbf{Q}, \mathbf{K}, \mathbf{V})$ without learnable parameters, whereas single-head self-attention (Definition~\ref{def:single_head_self}) projects queries, keys, and values from the same input $\mathbf{X}$ using the learnable matrices $(\bm{\Theta}_{\mathrm{q}}, \bm{\Theta}_{\mathrm{k}}, \bm{\Theta}_{\mathrm{v}})$. By keeping $\att_{\mathbf{M}}$ separate, we can reuse the same formula when queries and keys come from two different sequences in the case of cross-attention (Subsection~\ref{sec:cross_attn}). First, however, we combine several self-attention heads in parallel to introduce multi-head self-attention.

\subsection{Multi-Head Self-Attention}\label{sec:mha_mask}

A single attention head computes only one set of weights $(a_{i1}, \dots, a_{in})$ for each observation $i$. In practice, an observation often depends on several other observations in different ways at the same time. In a sentence, for instance, a verb may need to agree grammatically with a distant subject while also tracking an adjacent adverb. If a single head had to combine both relationships into one set of weights, those distinct signals would be averaged together.

\begin{figure}[htbp]
  \centering
  \includegraphics[width=\textwidth]{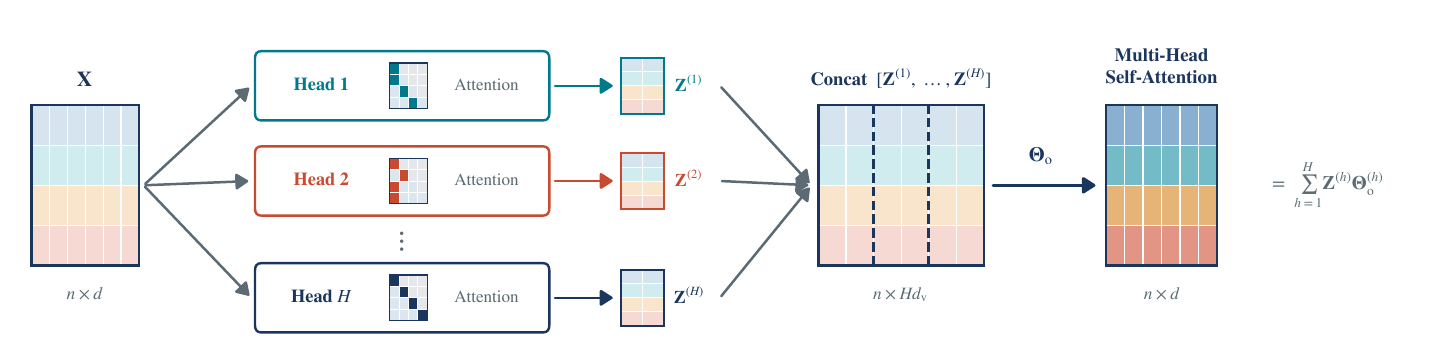}
  \caption{\label{fig:mha}Multi-head self-attention. Input representations $\mathbf{X} \in \R^{n \times d}$ pass through $H$ parallel attention heads with separate parameters. Their outputs $\mathbf{Z}^{(1)}, \dots, \mathbf{Z}^{(H)} \in \R^{n \times d_{\mathrm{v}}}$ are concatenated horizontally and multiplied by $\bm{\Theta}_{\mathrm{o}}$ to return an $n \times d$ matrix, which equals the sum $\sum_{h=1}^H \mathbf{Z}^{(h)}\bm{\Theta}_{\mathrm{o}}^{(h)}$.}
\end{figure}

A natural way to address this limitation is via \emph{multi-head attention} \citep{vaswani2017attention}, which combines $H$ attention heads in parallel, each operating in a lower-dimensional subspace of width $d_{\mathrm{k}} = d_{\mathrm{v}} = d / H$ (assuming $H$ divides $d$). Each head $h \in [H]$ has its own parameter matrices $(\bm{\Theta}_{\mathrm{q}}^{(h)}, \bm{\Theta}_{\mathrm{k}}^{(h)}, \bm{\Theta}_{\mathrm{v}}^{(h)})$ and computes its own output matrix $\mathbf{Z}^{(h)} \in \R^{n \times d_{\mathrm{v}}}$. As shown in Figure~\ref{fig:mha}, the $H$ output matrices are concatenated side by side into an $n \times (H d_{\mathrm{v}})$ matrix and multiplied by a learnable output projection matrix $\bm{\Theta}_{\mathrm{o}} \in \R^{(H d_{\mathrm{v}}) \times d}$ to return an updated representation matrix in $\R^{n \times d}$.

\begin{definition}[Multi-Head Self-Attention]\label{def:mha}
Fix an integer $H \ge 1$ which represents the number of heads. Write the key and value dimensions of the head as $d_{\mathrm{k}}, d_{\mathrm{v}}$ (conventionally $d_{\mathrm{k}} = d_{\mathrm{v}} = d / H$). For each head $h \in [H]$, let $\bm{\Theta}_{\mathrm{q}}^{(h)}, \bm{\Theta}_{\mathrm{k}}^{(h)} \in \R^{d \times d_{\mathrm{k}}}$ and $\bm{\Theta}_{\mathrm{v}}^{(h)} \in \R^{d \times d_{\mathrm{v}}}$, and let $\bm{\Theta}_{\mathrm{o}} \in \R^{(H d_{\mathrm{v}}) \times d}$ be a projection matrix for the output that is partitioned vertically into blocks $\bm{\Theta}_{\mathrm{o}}^{(h)} \in \R^{d_{\mathrm{v}} \times d}$. \emph{Multi-head self-attention} $\satt_{\mathbf{M}} : \R^{n \times d} \to \R^{n \times d}$ is defined by
\begin{equation}\label{eq:mha}
  \begin{aligned}
    \mathbf{Z}^{(h)} &= \att_{\mathbf{M}}\!\bigl(\mathbf{X}\bm{\Theta}_{\mathrm{q}}^{(h)},\; \mathbf{X}\bm{\Theta}_{\mathrm{k}}^{(h)},\; \mathbf{X}\bm{\Theta}_{\mathrm{v}}^{(h)}\bigr), \qquad h \in [H], \\
    \satt_{\mathbf{M}}(\mathbf{X})
    &= \bigl[\mathbf{Z}^{(1)}, \dots, \mathbf{Z}^{(H)}\bigr]\bm{\Theta}_{\mathrm{o}}
    = \sum_{h=1}^H \mathbf{Z}^{(h)}\bm{\Theta}_{\mathrm{o}}^{(h)}.
  \end{aligned}
\end{equation}
\end{definition}

The sum on the right-hand side of \eqref{eq:mha} shows how each head contributes to the $d$-dimensional output \citep{elhage2021mathematical}. Head $h$ adds the matrix $\mathbf{A}^{(h)} \mathbf{X} \bigl(\bm{\Theta}_{\mathrm{v}}^{(h)} \bm{\Theta}_{\mathrm{o}}^{(h)}\bigr)$ to the output. Its contribution is governed by two $d \times d$ matrix products of rank at most $d_{\mathrm{k}}$ and $d_{\mathrm{v}}$: $\bm{\Theta}_{\mathrm{q}}^{(h)}(\bm{\Theta}_{\mathrm{k}}^{(h)})^\top$ determines the attention weights $\mathbf{A}^{(h)}$, and $\bm{\Theta}_{\mathrm{v}}^{(h)}\bm{\Theta}_{\mathrm{o}}^{(h)}$ maps the averaged vectors back into $\R^d$. When $d_{\mathrm{k}} = d_{\mathrm{v}} = d/H$, all $H$ heads together have $4d^2$ parameters, matching the parameter count of a single full-width head.

In summary, whereas single-head self-attention (Definition~\ref{def:single_head_self}) forms one weighted average per row in $\R^{n \times d_{\mathrm{v}}}$, multi-head self-attention (Definition~\ref{def:mha}) combines $H$ attention heads in parallel and projects back to the input space $\R^{n \times d}$, allowing the map to be composed across transformer blocks in Section~\ref{sec:architecture}. Before turning to transformer blocks, we extend both single-head and multi-head attention from one sequence to pairs of sequences in Subsection~\ref{sec:cross_attn}.

\subsection{Cross-Attention Between Two Sequences}\label{sec:cross_attn}

So far, queries, keys, and values have all been projected from the same representation matrix $\mathbf{X} \in \R^{n \times d}$, which is why Definitions~\ref{def:single_head_self} and~\ref{def:mha} are called \emph{self-attention}. Some problems instead involve two distinct sequences. In machine translation, for example, we observe a source sentence of length $m$ (say in French) and generate a target sentence of length $n$ (say in English). When updating the representation at position $i \in [n]$ of the target sentence, intuitively, in addition to the previous positions in the target sentence, the model also needs to look up relevant tokens across the $m$ positions of the source sentence.

Formally, we extend Definition~\ref{def:sdp_attn} to rectangular matrices by letting $\att_{\mathbf{M}} : \R^{n \times d_{\mathrm{k}}} \times \R^{m \times d_{\mathrm{k}}} \times \R^{m \times d_{\mathrm{v}}} \to \R^{n \times d_{\mathrm{v}}}$ apply \eqref{eq:sdp_attn} whenever $\mathbf{Q} \in \R^{n \times d_{\mathrm{k}}}$ has $n$ rows, $\mathbf{K} \in \R^{m \times d_{\mathrm{k}}}$ and $\mathbf{V} \in \R^{m \times d_{\mathrm{v}}}$ have $m$ rows, and the mask $\mathbf{M} \in \{0, -\infty\}^{n \times m}$ has at least one zero entry in every row. In that case, the score matrix $\mathbf{S} = \mathbf{Q}\mathbf{K}^\top / \sqrt{d_{\mathrm{k}}}$ and weight matrix $\mathbf{A} = \smaxrow(\mathbf{S} + \mathbf{M})$ have shape $n \times m$, so row $i \in [n]$ of $\mathbf{A}$ is a probability distribution over the $m$ source positions and $\mathbf{Z} = \mathbf{A}\mathbf{V}$ has shape $n \times d_{\mathrm{v}}$. Writing $\mathbf{X}_{\mathrm{tgt}} \in \R^{n \times d}$ and $\mathbf{X}_{\mathrm{src}} \in \R^{m \times d}$ for the matrices whose rows hold the representations of the $n$ target and $m$ source observations, we obtain parameterized \emph{cross-attention} by projecting queries from $\mathbf{X}_{\mathrm{tgt}}$ and keys and values from $\mathbf{X}_{\mathrm{src}}$.

\begin{definition}[Single-Head and Multi-Head Cross-Attention]\label{def:cross_attn}
Let $\mathbf{X}_{\mathrm{tgt}} \in \R^{n \times d}$ and $\mathbf{X}_{\mathrm{src}} \in \R^{m \times d}$ be target and source representation matrices, and let $\mathbf{M} \in \{0, -\infty\}^{n \times m}$ be a mask matrix whose rows each contain at least one zero entry.
\begin{enumerate}
  \item Given projection matrices $\bm{\Theta}_{\mathrm{q}}, \bm{\Theta}_{\mathrm{k}} \in \R^{d \times d_{\mathrm{k}}}$ and $\bm{\Theta}_{\mathrm{v}} \in \R^{d \times d_{\mathrm{v}}}$, \emph{single-head cross-attention} maps $(\mathbf{X}_{\mathrm{tgt}}, \mathbf{X}_{\mathrm{src}})$ to
  \[
    \att_{\mathbf{M}}\!\bigl(\mathbf{X}_{\mathrm{tgt}}\bm{\Theta}_{\mathrm{q}},\; \mathbf{X}_{\mathrm{src}}\bm{\Theta}_{\mathrm{k}},\; \mathbf{X}_{\mathrm{src}}\bm{\Theta}_{\mathrm{v}}\bigr) \in \R^{n \times d_{\mathrm{v}}}.
  \]
  \item Given $H \ge 1$ heads with parameters $\{(\bm{\Theta}_{\mathrm{q}}^{(h)}, \bm{\Theta}_{\mathrm{k}}^{(h)}, \bm{\Theta}_{\mathrm{v}}^{(h)})\}_{h=1}^H$ and output projection matrix $\bm{\Theta}_{\mathrm{o}} \in \R^{(H d_{\mathrm{v}}) \times d}$ partitioned vertically into blocks $\bm{\Theta}_{\mathrm{o}}^{(h)} \in \R^{d_{\mathrm{v}} \times d}$, \emph{multi-head cross-attention} $\catt_{\mathbf{M}} : \R^{n \times d} \times \R^{m \times d} \to \R^{n \times d}$ is defined by
  \begin{equation}\label{eq:cross_mha}
    \begin{aligned}
      \mathbf{Z}^{(h)} &= \att_{\mathbf{M}}\!\bigl(\mathbf{X}_{\mathrm{tgt}}\bm{\Theta}_{\mathrm{q}}^{(h)},\; \mathbf{X}_{\mathrm{src}}\bm{\Theta}_{\mathrm{k}}^{(h)},\; \mathbf{X}_{\mathrm{src}}\bm{\Theta}_{\mathrm{v}}^{(h)}\bigr), \qquad h \in [H], \\
      \catt_{\mathbf{M}}(\mathbf{X}_{\mathrm{tgt}}, \mathbf{X}_{\mathrm{src}})
      &= \bigl[\mathbf{Z}^{(1)}, \dots, \mathbf{Z}^{(H)}\bigr]\bm{\Theta}_{\mathrm{o}}
      = \sum_{h=1}^H \mathbf{Z}^{(h)}\bm{\Theta}_{\mathrm{o}}^{(h)}.
    \end{aligned}
  \end{equation}
\end{enumerate}
\end{definition}

When $\mathbf{X}_{\mathrm{tgt}} = \mathbf{X}_{\mathrm{src}} = \mathbf{X} \in \R^{n \times d}$, multi-head cross-attention reduces to multi-head self-attention, $\catt_{\mathbf{M}}(\mathbf{X}, \mathbf{X}) = \satt_{\mathbf{M}}(\mathbf{X})$. More generally, $\satt_{\mathbf{M}}$ exchanges information within a single sequence of length $n$, whereas $\catt_{\mathbf{M}}$ updates a target sequence of length $n$ using keys and values from a source sequence of length $m$, with both returning matrices in $\R^{n \times d}$. Having specified these attention maps, we next combine them with position-wise feedforward networks, layer normalization, and residual connections in Section~\ref{sec:architecture} to form transformer blocks and full transformer architectures.

\section{The Transformer Architecture and Other Modalities}\label{sec:architecture}

In Section~\ref{sec:attention}, we described how multi-head attention shares information across observations. In a transformer model, multi-head attention is paired with three standard neural-network components: feedforward neural networks, layer normalization, and residual connections. Together, these components define a transformer block (Figure~\ref{fig:vanilla_block}), and $L$ such blocks are composed to form the embedding transformation $F_{\theta,n}$ in Figure~\ref{fig:three_components}.

We review these components and specify a complete transformer block in Subsection~\ref{sec:sublayers}. In Subsection~\ref{sec:families}, we combine $F_{\theta,n}$ with input embeddings and output emission maps to form encoder-only, decoder-only, and encoder-decoder transformer architectures. We then review common architectural variations and adaptations to different data modalities in Subsections~\ref{sec:variants} and~\ref{sec:modalities}.

\subsection{Building Blocks of Transformers}\label{sec:sublayers}

Within each transformer block, multi-head attention exchanges information across the $n$ rows of the representation matrix. To introduce nonlinearity within each observation, attention is paired with a \emph{feedforward neural network} applied in a position-wise manner. By position-wise, we mean a map from $\R^d$ to $\R^d$ that acts separately on each row with the same parameters shared across all $n$ positions.

\begin{definition}[Feedforward Neural Network]\label{def:ffn}
For hidden width $d_{\mathrm{f}} \ge 1$ (conventionally $d_{\mathrm{f}} = 4d$; \citealp{vaswani2017attention}), weight matrices $\bm{\Theta}_1 \in \R^{d \times d_{\mathrm{f}}}$ and $\bm{\Theta}_2 \in \R^{d_{\mathrm{f}} \times d}$, bias vectors $\bm{\alpha}_1 \in \R^{d_{\mathrm{f}}}$ and $\bm{\alpha}_2 \in \R^d$, and entrywise activation $\sigma : \R \to \R$, a \emph{feedforward neural network} maps each vector $\mathbf{x} \in \R^d$ to $\NN(\mathbf{x}) = \bm{\Theta}_2^\top \sigma(\bm{\Theta}_1^\top \mathbf{x} + \bm{\alpha}_1) + \bm{\alpha}_2 \in \R^d$. Applied in a position-wise manner to a matrix $\mathbf{X} \in \R^{n \times d}$, $\NN : \R^{n \times d} \to \R^{n \times d}$ acts independently on each row $\mathbf{x}_i^\top$ by
\begin{equation}\label{eq:ffn}
  \bigl[\NN(\mathbf{X})\bigr]_{i,:}
  = \sigma\!\bigl(\mathbf{x}_i^\top \bm{\Theta}_1 + \bm{\alpha}_1^\top\bigr)\bm{\Theta}_2 + \bm{\alpha}_2^\top,
  \qquad i \in [n].
\end{equation}
In our basic transformer specification, $\sigma(t) = \max(0, t)$ is chosen to be the ReLU activation function.
\end{definition}

The map $\NN$ here is a ReLU feedforward neural network with one hidden layer applied separately to every row. Multi-head attention $\satt_{\mathbf{M}}$ and $\NN$ therefore play complementary roles inside a block: attention mixes information across rows, whereas $\NN$ transforms features nonlinearly within each row.

To maintain stability, the representation vectors within a transformer are ``normalized". This is done via \emph{layer normalization} \citep{ba2016layer}, which standardizes each observation's vector across its $d$ coordinates.

\begin{definition}[Layer Normalization]\label{def:ln}
Given learnable vector parameters $\bm{\gamma}, \bm{\beta} \in \R^d$ and a numerical constant $\epsilon > 0$ (typically $\epsilon = 10^{-5}$), the \emph{layer normalization} map $\LN: \R^d \to \R^d$ acts on an input vector $\mathbf{x} \in \R^d$ according to
\begin{equation}\label{eq:ln}
  \bar{x} = \frac{1}{d}\sum_{r=1}^d x_r,
  \qquad
  \widehat{\sigma}^2(\mathbf{x}) = \frac{1}{d}\sum_{r=1}^d (x_r - \bar{x})^2,
  \qquad
  \LN_{\bm{\gamma},\bm{\beta}}(\mathbf{x})
  = \bm{\gamma} \odot \frac{\mathbf{x} - \bar{x}\mathbf{1}_d}{\sqrt{\widehat{\sigma}^2(\mathbf{x}) + \epsilon}} + \bm{\beta},
\end{equation}
where $\odot$ denotes entrywise multiplication. We suppress the subscripts $(\bm{\gamma}, \bm{\beta})$ and write $\LN(\cdot)$ when the parameters are clear from context. For a matrix $\mathbf{X} \in \R^{n \times d}$, $\LN(\mathbf{X})$ applies \eqref{eq:ln} separately to each row.
\end{definition}

Unlike standard variable standardization in statistics, which centers and scales each column across the $n$ observations, layer normalization standardizes across the $d$ coordinates within each observation's row. Because it acts separately on each row without coupling distinct observations, layer normalization respects causal masking. The constant $\epsilon > 0$ is for numerical stability when $\widehat{\sigma}^2$ is close to $0$. 

The final component to specify is residual connections. In an ordinary feedforward neural network, each layer maps the previous representation $\mathbf{X}$ directly to a new matrix $g(\mathbf{X})$. When many layers are composed, repeated Jacobian multiplications during backpropagation (Supplementary Material Section~\ref{supp:dl_foundations}) can cause gradients in early layers to vanish or explode. To alleviate this issue, a \emph{residual connection} \citep{he2016deep} retains the input $\mathbf{X}$ and models an additive update, mapping $\mathbf{X}$ to $\mathbf{X} + g(\mathbf{X})$.

\begin{figure}[htbp]
  \centering
  \includegraphics[width=\textwidth]{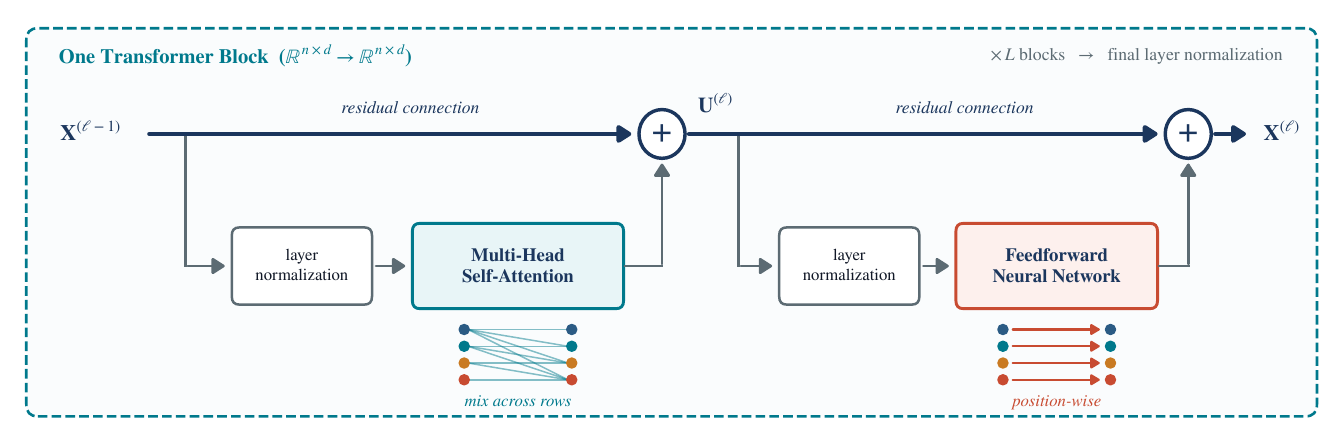}
  \caption{\label{fig:vanilla_block}One pre-norm transformer block. Two residual connections update $\mathbf{X}^{(\ell-1)}$ through $\mathbf{U}^{(\ell)}$ to $\mathbf{X}^{(\ell)}$ by adding two sublayer outputs: $\LN \to \text{Multi-Head Self-Attention}$ (exchanging information across rows) and $\LN \to \text{Feedforward Neural Network}$ (transforming each row independently). The embedding transformation $F_{\theta,n}$ composes $L$ such blocks and applies a final layer normalization $\LN$.}
\end{figure}

Inside a transformer block, multi-head attention and the feedforward neural network each act as a residual update $g$, called a \emph{sublayer}. When we combine layer normalization with a sublayer, we must choose whether to normalize before or after the residual addition. The original transformer of \citet{vaswani2017attention} normalized after the addition, computing $\LN(\mathbf{X} + g(\mathbf{X}))$, a convention known as \emph{post-norm}. Most modern transformers instead normalize the input to each sublayer, computing $\mathbf{X} + g(\LN(\mathbf{X}))$, a convention known as \emph{pre-norm}, as in GPT-2 \citep{radford2019language} and analyzed by \citet{xiong2020layer}. We compare pre-norm and post-norm in Subsection~\ref{sec:variants}. Because the pre-norm convention is standard in modern transformers, we adopt it for our basic transformer block (Figure~\ref{fig:vanilla_block}).

\begin{definition}[Transformer Block and Embedding Transformation]\label{def:ref_block}
Given $\ell \in [L]$ that indexes blocks and a mask $\mathbf{M} \in \{0, -\infty\}^{n \times n}$, a \emph{transformer block} $\Bpre^{(\ell)} : \R^{n \times d} \to \R^{n \times d}$ maps $\mathbf{X}^{(\ell-1)}$ to $\mathbf{X}^{(\ell)}$ via
\begin{equation}\label{eq:prenorm}
  \mathbf{U}^{(\ell)} = \mathbf{X}^{(\ell-1)} + \satt_{\mathbf{M}}^{(\ell)}\!\bigl(\LN(\mathbf{X}^{(\ell-1)})\bigr),
  \qquad
  \mathbf{X}^{(\ell)} = \mathbf{U}^{(\ell)} + \NN^{(\ell)}\!\bigl(\LN(\mathbf{U}^{(\ell)})\bigr),
\end{equation}
where each block has its own parameters for $\satt_{\mathbf{M}}^{(\ell)}$ and $\NN^{(\ell)}$ (we write superscript $(\ell,h)$ for the matrices $\bm{\Theta}_{\mathrm{q}}^{(\ell,h)}, \bm{\Theta}_{\mathrm{k}}^{(\ell,h)}, \bm{\Theta}_{\mathrm{v}}^{(\ell,h)}, \bm{\Theta}_{\mathrm{o}}^{(\ell,h)}$ of head $h$ inside block $\ell$), and every occurrence of $\LN$ has its own learnable parameters $(\bm{\gamma}, \bm{\beta})$. The \emph{embedding transformation} $F_{\theta,n} : \R^{n \times d} \to \R^{n \times d}$ composes $L$ transformer blocks and applies a final layer normalization (with its own parameters):
\begin{equation}\label{eq:body}
  \mathbf{H} = F_{\theta,n}(\mathbf{X}^{(0)})
  = \LN\!\Bigl(\bigl(\Bpre^{(L)} \circ \cdots \circ \Bpre^{(1)}\bigr)(\mathbf{X}^{(0)})\Bigr).
\end{equation}
\end{definition}

We write $F_{\theta,n}^{\mathrm{enc}}$ when every block in $F_{\theta,n}$ uses the unmasked matrix $\mathbf{M} = \mathbf{0}$, and $F_{\theta,n}^{\mathrm{c}}$ when every block uses the causal mask $\Mc$. Across all $L$ blocks of $F_{\theta,n}$, multi-head attention is the only operation where distinct observations interact, while every layer normalization and feedforward network acts separately on each row. Because $F_{\theta,n}$ operates entirely within $\R^{n \times d}$, we next pair it with input embeddings and output emission maps in Subsection~\ref{sec:families} to form encoder-only, decoder-only, and encoder-decoder transformer architectures.

\subsection{Input Embedding, Output Emission, and Three Architectures}\label{sec:families}

With the embedding transformation $F_{\theta,n} : \R^{n \times d} \to \R^{n \times d}$ in place, we return to the three-part decomposition \eqref{eq:pipeline} to connect $F_{\theta,n}$ to observed discrete sequences $s = (s_1, \dots, s_n) \in \mathcal{V}^n$. Here $\mathcal{V}$ is a finite vocabulary of tokens identified with $\{1, \dots, |\mathcal{V}|\}$, and $n \le N$, where $N$ is a chosen upper bound on sequence length (often called the \emph{maximum context length}). The input embedding $E_{\theta,n}$ looks up each token $s_i$ in a learnable matrix $\bm{\Theta}_{\mathrm{e}} \in \R^{|\mathcal{V}| \times d}$ and adds a learnable position vector $\pos(i) \in \R^d$:
\begin{equation}\label{eq:discrete_adapter}
  E_{\theta,n}(s) = \mathbf{X}_{\mathrm{tok}}(s) + \mathbf{X}_{\mathrm{pos},n} \in \R^{n \times d},
  \qquad
  \bigl[E_{\theta,n}(s)\bigr]_{i,:} = \mathbf{e}_{s_i}^\top \bm{\Theta}_{\mathrm{e}} + \pos(i)^\top,
\end{equation}
where $\mathbf{e}_v \in \{0,1\}^{|\mathcal{V}|}$ is the $v$-th standard basis vector, row $i$ of $\mathbf{X}_{\mathrm{tok}}(s) \in \R^{n \times d}$ is $\mathbf{e}_{s_i}^\top \bm{\Theta}_{\mathrm{e}}$, and row $i$ of $\mathbf{X}_{\mathrm{pos},n} \in \R^{n \times d}$ is $\pos(i)^\top$. Row $v$ of $\bm{\Theta}_{\mathrm{e}}$ is a learned $d$-dimensional vector representing symbol $v$. Because attention compares vectors solely through inner products and does not inspect row indices, without added positional information, under unmasked attention two identical tokens at different positions would receive identical representations. The added vector $\pos(i)$ distinguishes position $i$ from other positions in the sequence.

\begin{figure}[htbp]
  \centering
  \includegraphics[width=\textwidth]{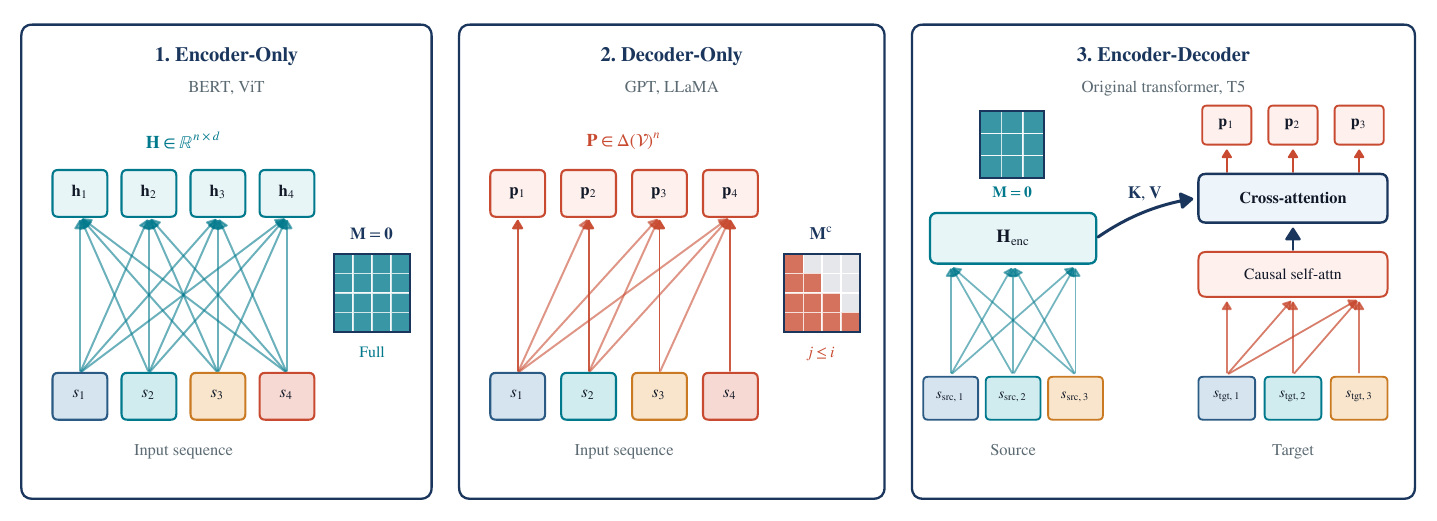}
  \caption{\label{fig:families}The three standard transformer architectures. Left: Encoder-only ($\Enc_{\theta,n}$, $\mathbf{M}=\mathbf{0}$) attends over all positions bidirectionally to produce contextual representations $\mathbf{H} \in \R^{n \times d}$\citep{devlin2019bert}. Center: Decoder-only ($\Dec_{\theta,n}$, $\Mc$) restricts row $i$ to positions $1, \dots, i$ and emits categorical distributions $\mathbf{p}_i \in \Delta(\mathcal{V})$\citep{radford2019language}. Right: Encoder-decoder ($\EncDec_{\theta,m,n}$) encodes a source sequence bidirectionally into $\mathbf{H}_{\mathrm{enc}}$ and passes keys and values via cross-attention into a causal target decoder \citep{vaswani2017attention,raffel2020exploring}.}
\end{figure}

We now consider combining $E_{\theta,n}$ and $F_{\theta,n}$ with different attention masks and output emission maps $R_{\theta,n}$ for different downstream tasks. There are three standard combinations that appear throughout the literature (Figure~\ref{fig:families} and Table~\ref{tab:families}):
\begin{enumerate}
  \item \emph{Encoder-only ($\Enc_{\theta,n}$).} Suppose we observe an entire sequence $s = (s_1, \dots, s_n)$ at once and want context-dependent representations for predicting a sequence-level response (such as document classification) or predicting masked entries. Every position is allowed to attend to all $n$ positions using the unmasked matrix $\mathbf{M} = \mathbf{0}$, producing $\mathbf{H} = \Enc_{\theta,n}(s) = F_{\theta,n}^{\mathrm{enc}}(E_{\theta,n}(s)) \in \R^{n \times d}$. Here $\Enc_{\theta,n} = F_{\theta,n}^{\mathrm{enc}} \circ E_{\theta,n}$ comprises the first two maps of \eqref{eq:pipeline} and is paired with a task-specific output emission $R_{\theta,n}$ (Subsection~\ref{sec:mlm}).
  \item \emph{Decoder-only ($\Dec_{\theta,n}$).} Suppose instead that we want to model the joint distribution of a sequence or generate tokens sequentially from left to right. The causal mask $\Mc$ is applied to every transformer block so that row $i$ depends only on the previous positions $1, \dots, i$, giving $\mathbf{H} = F_{\theta,n}^{\mathrm{c}}(E_{\theta,n}(s))$. The output emission map then multiplies $\mathbf{H}$ by $\bm{\Theta}_{\mathrm{u}} \in \R^{d \times |\mathcal{V}|}$ (often called the \emph{unembedding matrix}) to form $\bm{\Lambda} = \mathbf{H}\bm{\Theta}_{\mathrm{u}} \in \R^{n \times |\mathcal{V}|}$, whose entries are unnormalized log-probabilities known as \emph{logits} (as in multinomial logistic regression). We can then apply softmax in a row-wise fashion to convert $\bm{\Lambda}$ into categorical probability distributions over $\mathcal{V}$:
  \begin{equation}\label{eq:decoder_map}
    \Dec_{\theta,n}(s) = \smaxrow\!\Bigl(F_{\theta,n}^{\mathrm{c}}\bigl(E_{\theta,n}(s)\bigr)\bm{\Theta}_{\mathrm{u}}\Bigr) \in \Delta(\mathcal{V})^n.
  \end{equation}
  One complete evaluation of a transformer from inputs to outputs is called a \emph{forward pass}. In Subsection~\ref{sec:mle}, we describe how evaluating $\Dec_{\theta,n}$ defines an autoregressive probability distribution over sequences.
  \item \emph{Encoder-decoder ($\EncDec_{\theta,m,n}$).} Finally, suppose we want to map an observed source sequence $s_{\mathrm{src}} \in \mathcal{V}_{\mathrm{s}}^m$ of length $m$ to a target sequence $s_{\mathrm{tgt}} \in \mathcal{V}_{\mathrm{t}}^n$ of length $n$, as in machine translation (the encoder and the decoder have separate parameters, including separate input embeddings, layer normalizations, and sublayer weights; we write $E_{\theta,n}^{\mathrm{tgt}}$ for the target input embedding). An unmasked encoder first maps $s_{\mathrm{src}}$ to $\mathbf{H}_{\mathrm{enc}} = \Enc_{\theta,m}(s_{\mathrm{src}}) \in \R^{m \times d}$. Starting from $\mathbf{X}^{(0)} = E_{\theta,n}^{\mathrm{tgt}}(s_{\mathrm{tgt}})$, the target embedding transformation takes $\mathbf{H}_{\mathrm{enc}}$ as a second argument and inserts one multi-head cross-attention sublayer \eqref{eq:cross_mha} between the causal self-attention update that produces $\mathbf{U}^{(\ell)}$ in \eqref{eq:prenorm} and $\NN^{(\ell)}$ inside every block $\ell \in [L]$:
  \[
    \begin{aligned}
      \mathbf{W}^{(\ell)} &= \mathbf{U}^{(\ell)} + \catt_{\mathbf{0}}^{(\ell)}\!\bigl(\LN(\mathbf{U}^{(\ell)}),\; \mathbf{H}_{\mathrm{enc}}\bigr), \\
      \mathbf{X}^{(\ell)} &= \mathbf{W}^{(\ell)} + \NN^{(\ell)}\!\bigl(\LN(\mathbf{W}^{(\ell)})\bigr),
    \end{aligned}
  \]
  where the subscript $\mathbf{0}$ in $\catt_{\mathbf{0}}^{(\ell)}$ denotes the $n \times m$ zero mask so every target position attends to all $m$ encoded source positions, and each $\LN$ again has its own parameters. The model then outputs $\EncDec_{\theta,m,n}(s_{\mathrm{src}}, s_{\mathrm{tgt}}) = \smaxrow\!\bigl(\LN(\mathbf{X}^{(L)})\bm{\Theta}_{\mathrm{u}}\bigr) \in \Delta(\mathcal{V}_{\mathrm{t}})^n$ with $\bm{\Theta}_{\mathrm{u}} \in \R^{d \times |\mathcal{V}_{\mathrm{t}}|}$.
\end{enumerate}

Taken together, the encoder-only, decoder-only, and encoder-decoder models share the same building blocks from Subsection~\ref{sec:sublayers} and differ only in their attention masks, the presence of cross-attention, and their output emission maps (Figure~\ref{fig:families} and Table~\ref{tab:families}). We give a high-level discussion parameter counts and computational costs of this basic transformer specification in   Supplementary Material Section~\ref{supp:param_cost}. Now that we have specified a concrete reference model, we next review common variations in Subsection~\ref{sec:variants}.

\begin{table}[htbp]
  \centering
  \begingroup\spacingset{1.15}
  \caption{\label{tab:families}The three standard transformer architectures for sequence data.}
  \footnotesize
  \setlength{\tabcolsep}{4.5pt}
  \begin{tabularx}{\textwidth}{@{}l >{\raggedright\arraybackslash}p{0.25\textwidth} >{\raggedright\arraybackslash}p{0.21\textwidth} >{\raggedright\arraybackslash}X@{}}
    \toprule
    Architecture & Function Signature & Attention Mask & Output Emission and Typical Use \\
    \midrule
    Encoder-only & $\Enc_{\theta,n} : \mathcal{V}^n \to \R^{n \times d}$ & Unmasked ($\mathbf{M}=\mathbf{0}$) & Paired with task-specific $R_{\theta,n}$ for classification, regression, or masked prediction \citep{devlin2019bert}. \\
    Decoder-only & $\Dec_{\theta,n} : \mathcal{V}^n \to \Delta(\mathcal{V})^n$ & Causal ($\Mc$) & Categorical distributions $\smaxrow(\mathbf{H}\bm{\Theta}_{\mathrm{u}})$ for autoregressive modeling \citep{radford2019language}. \\
    Encoder-decoder & $\EncDec_{\theta,m,n} : \mathcal{V}_{\mathrm{s}}^m \times \mathcal{V}_{\mathrm{t}}^n \to \Delta(\mathcal{V}_{\mathrm{t}})^n$ & Source unmasked; target causal + cross-attn & Conditional categorical distributions for sequence-to-sequence tasks \citep{vaswani2017attention,raffel2020exploring}. \\
    \bottomrule
  \end{tabularx}
  \endgroup
\end{table}

\subsection{Common Architectural Variations}\label{sec:variants}

In Subsections~\ref{sec:sublayers} and~\ref{sec:families}, we specified a basic transformer that can be used as a reference model. Readers who inspect commonly used transformer models in the literature will encounter a few recurring variants. We highlight a few of the most prominent variations below. 

\begin{figure}[htbp]
  \centering
  \includegraphics[width=0.94\textwidth]{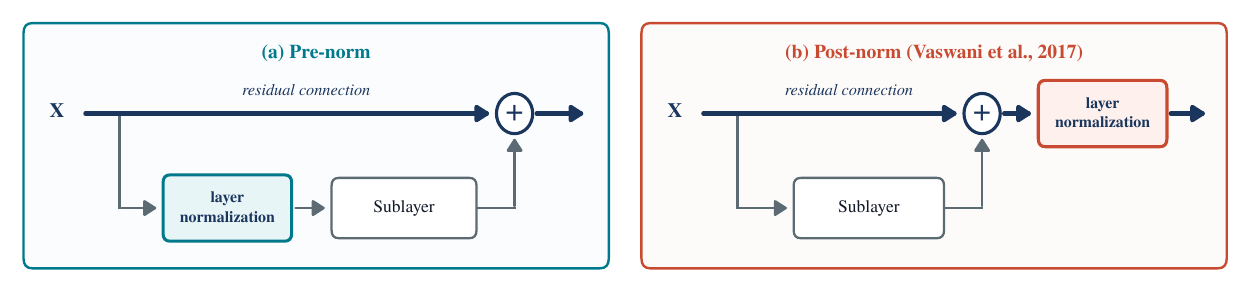}
  \caption{\label{fig:norm_placement}Comparison of normalization placement. (a)~Pre-norm applies layer normalization to each sublayer input before the residual addition, $\mathbf{X} + g(\LN(\mathbf{X}))$. (b)~Post-norm \citep{vaswani2017attention} applies layer normalization after each residual addition, $\LN(\mathbf{X} + g(\mathbf{X}))$.}
\end{figure}

\begin{enumerate}
  \item \emph{Post-norm versus pre-norm placement.} \citet{vaswani2017attention} and BERT \citep{devlin2019bert} apply layer normalization after each residual addition,
  \[
    \mathbf{U}^{(\ell)} = \LN\!\bigl(\mathbf{X}^{(\ell-1)} + \satt_{\mathbf{M}}^{(\ell)}(\mathbf{X}^{(\ell-1)})\bigr),
    \qquad
    \mathbf{X}^{(\ell)} = \LN\!\bigl(\mathbf{U}^{(\ell)} + \NN^{(\ell)}(\mathbf{U}^{(\ell)})\bigr),
  \]
  as shown in Figure~\ref{fig:norm_placement}(b). Most later models, including GPT-2 \citep{radford2019language}, use the pre-norm ordering in \eqref{eq:prenorm} (Figure~\ref{fig:norm_placement}(a)) because it keeps gradients stable across layers at initialization, which makes deep compositions of blocks easier to train \citep{xiong2020layer}.
  \item \emph{Smooth activations and shared embeddings.} Many models replace the ReLU activation in $\NN$ with a smooth function such as the Gaussian error linear unit, $\mathrm{GELU}(t) = t\,\Phi(t)$, where $\Phi$ is the standard normal cumulative distribution function \citep{hendrycks2016gaussian,devlin2019bert,radford2019language}. Language models also commonly tie the unembedding matrix to the input embedding matrix via $\bm{\Theta}_{\mathrm{u}} = \bm{\Theta}_{\mathrm{e}}^\top$, saving $|\mathcal{V}|d$ parameters \citep{press2017using,vaswani2017attention}.
  \item \emph{Positional encodings.} \citet{vaswani2017attention} define $\pos(i)$ deterministically using sine and cosine functions of different frequencies, whereas GPT and BERT estimate $\pos(1), \dots, \pos(N)$ as learnable vectors \citep{radford2018improving,devlin2019bert} (formulas appear in Supplementary Material Section~\ref{supp:tokens_pos}). Other models inject relative offsets $i - j$ directly into the attention scores rather than adding $\pos(i)$ at the input \citep{shaw2018self,su2024roformer}.
\end{enumerate}
Recent open decoder-only models such as LLaMA \citep{touvron2023llama} keep the pre-norm block in \eqref{eq:prenorm} while replacing layer normalization with a root-mean-square normalization \citep{zhang2019root}, replacing the ReLU network with a gated feedforward neural network \citep{shazeer2020glu}, and using rotary positional encodings \citep{su2024roformer}.

Notice that in each of these variations, an individual component is modified while the composition of the three maps in \eqref{eq:pipeline} remains intact. In particular, the embedding transformation $F_{\theta,n}$ remains a map from $\R^{n \times d}$ to $\R^{n \times d}$ regardless of which variant is chosen. We next discuss in Subsection~\ref{sec:modalities} how changing the surrounding maps $E_{\theta,n}$ and $R_{\theta,n}$ adapts the transformer to images, time series, and other data modalities.

\subsection{Adapting the Transformer to Other Modalities}\label{sec:modalities}

Up to this point, we have focused on sequences of discrete tokens from a vocabulary $\mathcal{V}$. Nothing inside the embedding transformation $F_{\theta,n} : \R^{n \times d} \to \R^{n \times d}$, however, assumes that its $n$ input rows represent words. In fact, when $\mathbf{M} = \mathbf{0}$ and no positional terms enter inside the blocks, $F_{\theta,n}$ treats the $n$ rows symmetrically. If we reorder the input rows by any $n \times n$ permutation matrix $\bm{\Pi}$, the output rows reorder in the exact same way:
\begin{equation}\label{eq:equiv}
  F_{\theta,n}^{\mathrm{enc}}(\bm{\Pi} \mathbf{X}) = \bm{\Pi}\, F_{\theta,n}^{\mathrm{enc}}(\mathbf{X})
  \qquad \text{for all } \mathbf{X} \in \R^{n \times d}.
\end{equation}
This property is known as \emph{permutation equivariance}. To verify \eqref{eq:equiv}, suppose we replace $\mathbf{X}$ by $\bm{\Pi}\mathbf{X}$, which maps $(\mathbf{Q}, \mathbf{K}, \mathbf{V})$ to $(\bm{\Pi}\mathbf{Q}, \bm{\Pi}\mathbf{K}, \bm{\Pi}\mathbf{V})$ and $\mathbf{S}$ to $\bm{\Pi}\mathbf{S}\bm{\Pi}^\top$. Because rowwise softmax commutes with row and column permutations and $\bm{\Pi}^\top \bm{\Pi} = \mathbf{I}_n$, we have $\smaxrow(\bm{\Pi}\mathbf{S}\bm{\Pi}^\top)\bm{\Pi}\mathbf{V} = \bm{\Pi}\,\smaxrow(\mathbf{S})\bm{\Pi}^\top \bm{\Pi}\mathbf{V} = \bm{\Pi}\,\smaxrow(\mathbf{S})\mathbf{V}$. Because $\LN$ and $\NN$ also act separately on each row, every block in $F_{\theta,n}^{\mathrm{enc}}$ commutes with $\bm{\Pi}$. Any sequential or spatial information therefore enters our basic transformer only through positional encodings and masks. 

To apply $F_{\theta,n}$ to continuous observations $\mathbf{c}_1, \dots, \mathbf{c}_n \in \R^{d_0}$ stacked in $\mathbf{C} \in \R^{n \times d_0}$, we replace the token lookup in \eqref{eq:discrete_adapter} with a learnable linear projection $\bm{\Theta}_{\mathrm{in}} \in \R^{d_0 \times d}$, setting $[E_{\theta,n}(\mathbf{C})]_{i,:} = \mathbf{c}_i^\top \bm{\Theta}_{\mathrm{in}} + \pos(i)^\top$. We then pair $F_{\theta,n}$ with an output emission map $R_{\theta,n}$ that is appropriate for the application. In Table~\ref{tab:modalities}, we summarize how $E_{\theta,n}$ and $R_{\theta,n}$ are adapted across modalities in representative architectures.

For images, in the Vision Transformer (ViT; \citealp{dosovitskiy2021image}), an image is partitioned into non-overlapping pixel patches, each flattened patch is linearly projected into $\R^d$, and a learned one-dimensional position vector is added per patch. To produce an image-level label, the output rows are summarized into a single vector, either by averaging (often called \emph{pooling}) or by reading out a dedicated \emph{summary row} (often called a \emph{class token}), and passed through a linear classifier to obtain class probabilities. A similar patch embedding and linear classifier on a summary row are applied to two-dimensional spectrograms in the Audio Spectrogram Transformer \citep{gong2021ast}. For video, three-dimensional space-time blocks are embedded in ViViT \citep{arnab2021vivit}, whereas \citet{bertasius2021space} embed two-dimensional frame patches and alternate spatial and temporal attention in TimeSformer. For time-series forecasting, \citet{nie2023time} embed short windows of consecutive time points as patches in PatchTST and pass the encoded representations through a linear layer to predict future values. For tabular data, in FT-Transformer \citep{gorishniy2021revisiting}, each numerical or categorical column is mapped into $\R^d$ with its own embedding parameters to preserve variable identity, unmasked attention is applied across columns, and the response is predicted from a summary row. Beyond grids and tables, positional terms are omitted to model unordered sets in Set Transformer \citep{lee2019set}, while amino-acid sequences are embedded directly as discrete tokens in protein language models \citep{rives2021biological}. For graphs, \citet{ying2021transformers} represent nodes as rows in Graphormer and add a learned bias indexed by shortest-path distance to each attention score (a structural modification inside $F_{\theta,n}$, akin to relative positional biases).

Across all of these settings (Table~\ref{tab:modalities}), the core embedding transformation $F_{\theta,n}$ remains the same while the input embedding $E_{\theta,n}$ and output emission $R_{\theta,n}$ are chosen to match the data modality and task. Having completed the architectural specification of the transformer for a given parameter vector $\theta$, we next review in Section~\ref{sec:training} how $\theta$ is estimated from observed data and how a fitted model is used to generate new sequences.

\begin{table}[htbp]
  \centering
  \begingroup\spacingset{1.15}
  \caption{\label{tab:modalities}Adapting the input embedding $E_{\theta,n}$ and output emission $R_{\theta,n}$ around the core embedding transformation $F_{\theta,n}$.}
  \small
  \begin{tabularx}{\textwidth}{@{}l >{\raggedright\arraybackslash}p{0.26\textwidth} >{\raggedright\arraybackslash}p{0.21\textwidth} >{\raggedright\arraybackslash}X@{}}
    \toprule
    Modality & Input Embedding $E_{\theta,n}$ & Position or Structure & Output Emission $R_{\theta,n}$ and Reference \\
    \midrule
    Text & Token lookup $\mathbf{e}_{s_i}^\top \bm{\Theta}_{\mathrm{e}}$ & 1D $\pos(i)$, $\Mc$ & Vocabulary softmax \citep{vaswani2017attention,radford2019language} \\
    Images & Linear projection of pixel patches & Learned 1D patch $\pos(i)$ & Classifier on pooled or summary row \citep{dosovitskiy2021image} \\
    Audio / Video & Spectrogram, frame, or 3D patches & Learned patch or time $\pos(i)$ & Classifier on summary or pooled row \citep{gong2021ast,bertasius2021space,arnab2021vivit} \\
    Time series & Linear projection of time windows & Temporal $\pos(i)$ & Linear multi-step forecast head \citep{nie2023time} \\
    Tabular & Per-column linear or lookup map & Column identity & Prediction head on summary row \citep{gorishniy2021revisiting} \\
    Sets / Graphs & Element or node projection & None (sets); shortest-path bias & Symmetric pooling or node head \citep{lee2019set,ying2021transformers} \\
    \bottomrule
  \end{tabularx}
  \endgroup
\end{table}

\section{Training and Generation}\label{sec:training}

In Sections~\ref{sec:attention} and~\ref{sec:architecture}, we specified the transformer as a deterministic function that maps inputs to outputs for a fixed parameter vector $\theta \in \Omega$. To fit $\theta$ from observed data or generate new observations, we now use these outputs to specify parametric probability distributions, which we denote by $q_\theta$ (writing $q_{\theta,n}$ for the resulting joint distribution over sequences of length $n$). In Subsection~\ref{sec:mle}, we describe how a causal decoder specifies a valid joint probability distribution over sequences so that the standard training objective is the negative log-likelihood. In Subsection~\ref{sec:mlm}, we contrast this autoregressive likelihood with supervised regression or classification and with masked training objectives for bidirectional encoders. In Subsection~\ref{sec:generation}, we review how a fitted causal decoder generates new sequences step by step.

\subsection{Autoregressive Likelihood and Parallel Training}\label{sec:mle}

Suppose we want to model the joint probability distribution of a discrete sequence $S = (S_1, \dots, S_n) \in \mathcal{V}^n$ of length $n \le N$. By the chain rule of probability, any joint probability mass function on $\mathcal{V}^n$ factors as a product of one-step conditionals:
\begin{equation}\label{eq:chain_rule}
  p(s_1, \dots, s_n) = \prod_{i=1}^n p(s_i \mid s_1, \dots, s_{i-1}).
\end{equation}
Here the initial segment $s_{1:i-1} = (s_1, \dots, s_{i-1})$ preceding position $i$ is called the \emph{prefix} at step $i$ (with an empty prefix at $i = 1$, where the factor is the marginal probability $p(s_1)$).

To parameterize \eqref{eq:chain_rule}, we model each conditional factor $p(\cdot \mid s_{1:i-1})$ by a categorical distribution $q_\theta(\cdot \mid s_{1:i-1}) \in \Delta(\mathcal{V})$ indexed by $\theta \in \Omega$. We want a single evaluation of the causal decoder $\Dec_{\theta,n} : \mathcal{V}^n \to \Delta(\mathcal{V})^n$ in \eqref{eq:decoder_map} to output all $n$ of these conditional distributions at once. It is customary to include a designated start-of-sequence symbol $\BOS \in \mathcal{V}$ and feed in the \emph{right-shifted input}
\begin{equation}\label{eq:shifted}
  \tilde{s} = (\BOS, s_1, s_2, \dots, s_{n-1}) \in \mathcal{V}^n.
\end{equation}
Every attention layer in $\Dec_{\theta,n}$ applies the causal mask $\Mc$, and every layer normalization, feedforward neural network, and multiplication by $\bm{\Theta}_{\mathrm{u}}$ acts separately row by row. Consequently, row $i$ of $\Dec_{\theta,n}(\tilde{s})$ depends only on $(\BOS, s_1, \dots, s_{i-1})$ and never on $s_i, \dots, s_n$. We therefore set $q_\theta(v \mid s_1, \dots, s_{i-1}) = [\Dec_{\theta,n}(\tilde{s})]_{i, v}$ for $v \in \mathcal{V}$, whose product defines the autoregressive sequence distribution
\begin{equation}\label{eq:ar_pmf}
  q_{\theta,n}(s_1, \dots, s_n)
  = \prod_{i=1}^n \bigl[\Dec_{\theta,n}(\tilde{s})\bigr]_{i,\, s_i},
  \qquad s \in \mathcal{V}^n.
\end{equation}
When sequences have variable lengths, it is also customary to append an end-of-sequence symbol $\EOS \in \mathcal{V}$ to each sequence and stop generation once $\EOS$ is drawn (or when the maximum length $N$ is reached).

Given a training sample $\mathcal{D} = \{s^{(1)}, \dots, s^{(n_{\mathrm{seq}})}\}$ of $n_{\mathrm{seq}}$ sequences of length $n$, treated as independent draws (an idealization when sequences are consecutive chunks of longer documents), the average per-token negative log-likelihood is
\begin{equation}\label{eq:nll}
  \widehat{\mathcal{L}}(\theta)
  = -\frac{1}{n_{\mathrm{seq}} n} \sum_{r=1}^{n_{\mathrm{seq}}} \log q_{\theta,n}(s^{(r)})
  = -\frac{1}{n_{\mathrm{seq}} n} \sum_{r=1}^{n_{\mathrm{seq}}} \sum_{i=1}^n \log \bigl[\Dec_{\theta,n}(\tilde{s}^{(r)})\bigr]_{i,\, s_i^{(r)}}.
\end{equation}
In machine learning, $-\log [\Dec_{\theta,n}(\tilde{s}^{(r)})]_{i, s_i^{(r)}}$ is called the tokenwise \emph{cross-entropy loss} between a point mass at $s_i^{(r)}$ and the predicted categorical distribution. Because $(n_{\mathrm{seq}} n)^{-1}$ does not depend on $\theta$, a minimizer of $\widehat{\mathcal{L}}(\theta)$, when one exists, is a maximum likelihood estimator for the parametric family $\{q_{\theta,n} : \theta \in \Omega\}$. On held-out sequences, model fit is frequently reported as \emph{perplexity}, $\exp(\widehat{\mathcal{L}}_{\mathrm{test}})$, the exponentiated average per-token negative log-likelihood (equivalently, the geometric mean of the inverse probabilities assigned to held-out tokens).

During training, every conditional term in \eqref{eq:nll} conditions on the observed prefix $(\BOS, s_1^{(r)}, \dots, s_{i-1}^{(r)})$ from the dataset rather than on tokens sampled from the model, a convention known as \emph{teacher forcing} \citep{williams1989learning}. Because causal masking prevents later tokens from affecting earlier rows, one forward pass of $\Dec_{\theta,n}$ on $\tilde{s}^{(r)}$ evaluates all $n$ log-likelihood terms in parallel across positions. For an encoder-decoder $\EncDec_{\theta,m,n}$, feeding a source sequence $s_{\mathrm{src}}$ and right-shifted target sequence $\tilde{s}_{\mathrm{tgt}} = (\BOS, s_{\mathrm{tgt},1}, \dots, s_{\mathrm{tgt},n-1})$ similarly defines the conditional distribution $q_{\theta,n}(s_{\mathrm{tgt}} \mid s_{\mathrm{src}}) = \prod_{i=1}^n [\EncDec_{\theta,m,n}(s_{\mathrm{src}}, \tilde{s}_{\mathrm{tgt}})]_{i, s_{\mathrm{tgt},i}}$. We fit $\EncDec_{\theta,m,n}$ on paired sequences $(s_{\mathrm{src}}^{(r)}, s_{\mathrm{tgt}}^{(r)})$ by minimizing the corresponding conditional negative log-likelihood. Supplementary Material Section~\ref{supp:worked_example} contains a complete hand-checkable numerical example of $\Dec_{\theta,n}$ and $q_{\theta,n}$ on a three-word sequence.

\subsection{Supervised and Masked Training Objectives}\label{sec:mlm}

In Subsection~\ref{sec:mle}, we used a causal decoder to model the joint distribution of a sequence from left to right. In many problems, however, we use an unmasked encoder $\Enc_{\theta,n}$ instead, either to predict a separate response from an observed sequence $s$ or to learn bidirectional representations from unlabeled sequences.

In supervised prediction from a labeled sample $\{(s^{(r)}, y^{(r)})\}_{r=1}^{n_{\mathrm{seq}}}$, we pair the encoded representations $\mathbf{H}^{(r)} = \Enc_{\theta,n}(s^{(r)}) \in \R^{n \times d}$ with an output emission map $R_{\theta,n}$. Let $\bar{\mathbf{h}}^{(r)} = n^{-1}\sum_{i=1}^n \mathbf{h}_i^{(r)} \in \R^d$ denote the average of the rows $(\mathbf{h}_i^{(r)})^\top$ of $\mathbf{H}^{(r)}$. For $C$-class classification with $y^{(r)} \in [C]$, we set $\mathbf{p}^{(r)} = R_{\theta,n}(\mathbf{H}^{(r)}) = \smax(\bm{\Theta}_{\mathrm{out}}^\top \bar{\mathbf{h}}^{(r)} + \bm{\alpha}_{\mathrm{out}}) \in \Delta_C$ with learnable parameters $\bm{\Theta}_{\mathrm{out}} \in \R^{d \times C}$ and $\bm{\alpha}_{\mathrm{out}} \in \R^C$, so that $q_\theta(y \mid s^{(r)}) = [\mathbf{p}^{(r)}]_y$. For a continuous response $\mathbf{y}^{(r)} \in \R^{d_y}$, we set $\hat{\mathbf{y}}^{(r)} = R_{\theta,n}(\mathbf{H}^{(r)}) = \bm{\Theta}_{\mathrm{out}}^\top \bar{\mathbf{h}}^{(r)} + \bm{\alpha}_{\mathrm{out}} \in \R^{d_y}$ with $\bm{\Theta}_{\mathrm{out}} \in \R^{d \times d_y}$ and $\bm{\alpha}_{\mathrm{out}} \in \R^{d_y}$. We then estimate $\theta$ by minimizing the categorical cross-entropy (multinomial negative log-likelihood) or the average squared-error loss,
\[
  \widehat{\mathcal{L}}_{\mathrm{cls}}(\theta)
  = -\frac{1}{n_{\mathrm{seq}}}\sum_{r=1}^{n_{\mathrm{seq}}} \log \bigl[\mathbf{p}^{(r)}\bigr]_{y^{(r)}},
  \qquad
  \widehat{\mathcal{L}}_{\mathrm{reg}}(\theta)
  = \frac{1}{2 n_{\mathrm{seq}}}\sum_{r=1}^{n_{\mathrm{seq}}} \bigl\|\mathbf{y}^{(r)} - \hat{\mathbf{y}}^{(r)}\bigr\|_2^2,
\]
where $\widehat{\mathcal{L}}_{\mathrm{reg}}(\theta)$ corresponds to Gaussian negative log-likelihood (up to constants) under isotropic homoscedastic errors.

Bidirectional encoders such as BERT \citep{devlin2019bert} are often first fitted on a large unlabeled sample $\{s^{(r)}\}_{r=1}^{n_{\mathrm{seq}}}$ of sequences $s^{(r)} = (s_1^{(r)}, \dots, s_n^{(r)}) \in \mathcal{V}^n$ (called \emph{pretraining}) before being adapted on a smaller labeled dataset by replacing $R_{\theta,n}$ and continuing optimization (called \emph{fine-tuning}). A standard pretraining objective for encoders is \emph{masked language modeling}. For each sequence $s^{(r)}$, we draw a nonempty random subset of positions $\mathcal{I} \subset [n]$ of size $|\mathcal{I}|$ (typically $15\%$ of the $n$ positions) and replace those entries with a designated mask symbol $\MASK \in \mathcal{V}$. This produces a masked sequence $s^{(r,\mathcal{I})} \in \mathcal{V}^n$ whose $j$-th entry equals $\MASK$ for $j \in \mathcal{I}$ and $s_j^{(r)}$ for $j \notin \mathcal{I}$. Using the vocabulary output emission $R_{\theta,n}(\mathbf{H}) = \smaxrow(\mathbf{H}\bm{\Theta}_{\mathrm{u}})$, we form the $n \times |\mathcal{V}|$ matrix of predicted probabilities $\mathbf{P}^{(r,\mathcal{I})} = R_{\theta,n}\bigl(\Enc_{\theta,n}(s^{(r,\mathcal{I})})\bigr) \in \Delta(\mathcal{V})^n$ and estimate $\theta$ by minimizing
\begin{equation}\label{eq:mlm}
  \widehat{\mathcal{L}}_{\mathrm{mask}}(\theta)
  = -\frac{1}{n_{\mathrm{seq}}}\sum_{r=1}^{n_{\mathrm{seq}}} \E_{\mathcal{I}}\!\left[
      \frac{1}{|\mathcal{I}|}\sum_{i \in \mathcal{I}}
      \log \bigl[\mathbf{P}^{(r,\mathcal{I})}\bigr]_{i,\, s_i^{(r)}}
    \right],
\end{equation}
where $\E_{\mathcal{I}}$ denotes expectation over the random subset $\mathcal{I}$, and entry $\bigl[\mathbf{P}^{(r,\mathcal{I})}\bigr]_{i,\, s_i^{(r)}}$ (row $i$, column $s_i^{(r)} \in \{1, \dots, |\mathcal{V}|\}$) is the predicted probability assigned at masked position $i \in \mathcal{I}$ to its true hidden token $s_i^{(r)}$ given the unmasked tokens $\{s_j^{(r)} : j \notin \mathcal{I}\}$. Unlike the causal objective \eqref{eq:nll}, in \eqref{eq:mlm} we condition on observations both earlier and later than position $i$, which has the form of a composite negative log-likelihood averaged across masked subsets \citep{varin2011overview}. In practice, representations from the pretrained encoder $\Enc_{\hat{\theta},n}$ transfer well to downstream classification and regression tasks. Unlike the one-sided conditionals $q_\theta(s_i \mid s_1, \dots, s_{i-1})$ of a causal model, which always multiply to a valid joint distribution via the chain rule \eqref{eq:chain_rule}, the fitted two-sided conditionals of a masked encoder need not come from any single joint distribution on $\mathcal{V}^n$ \citep{young2023inconsistencies}. The same issue arises in missing-data imputation when we treat hidden entries of $(S_1, \dots, S_n)$ as missing values and fit predictive models for each variable $S_i$ given all remaining variables $S_{-i} = (S_j)_{j \neq i}$ \citep{vanbuuren2006fully}. Although these conditional distributions can be used to predict hidden entries accurately, there need not exist any single joint distribution $p(s_1, \dots, s_n)$ whose conditionals match all $n$ fitted distributions simultaneously.

\subsection{Sequential Generation}\label{sec:generation}

During training, every token of an observed sequence $s^{(r)}$ is already known, so all $n$ conditional distributions in \eqref{eq:ar_pmf} can be evaluated in parallel in a single forward pass of $\Dec_{\theta,n}$. Once $\hat{\theta}$ has been fitted, we generate a new sequence one position at a time (starting from $\BOS$ and stopping at $\EOS$ or length $N$), because token $s_t$ must be sampled from $q_{\hat{\theta}}(\cdot \mid s_1, \dots, s_{t-1})$ before it can be supplied as input at step $t+1$. This sequential procedure is standard \emph{ancestral sampling}.

In practice, rather than drawing directly from $q_{\hat{\theta}}(\cdot \mid s_1, \dots, s_{t-1})$, practitioners often modify the conditional distribution at each step to favor higher-probability tokens. Common heuristics include \emph{temperature scaling} (dividing the logits by a temperature $\tau > 0$ before applying softmax, which reduces to greedy $\arg\max$ decoding as $\tau \to 0^+$), \emph{top-$k$ sampling} \citep{fan2018hierarchical} (restricting to the $k$ most probable tokens and renormalizing), and \emph{top-$p$ (nucleus) sampling} \citep{holtzman2020curious} (restricting to the smallest set of tokens whose cumulative probability reaches $p \in (0,1]$). From a statistical perspective, under these modified sampling rules, the generated sequences are no longer draws from the fitted distribution $q_{\hat{\theta},n}$ estimated during training.

This completes our review of how the transformer maps from Section~\ref{sec:architecture} are trained by likelihood-based objectives and used to generate new sequences. With the full architecture, estimation, and sampling workflow in place, we turn in Section~\ref{sec:perspectives} to two connections between transformers and statistical modeling.

\section{Statistical Perspectives on the Transformer}\label{sec:perspectives}

In Sections~\ref{sec:attention} through~\ref{sec:training}, we specified how representations are transformed, likelihoods are defined, and sequences are generated in a basic transformer. Although this architecture originated in machine learning, we can relate its core operation directly to familiar estimators and regression problems in statistics. Here we selectively review two statistical perspectives. In Subsection~\ref{sec:kernel}, we examine the attention mechanism and relate it to nonparametric kernel regression. In Subsection~\ref{sec:selection}, we use a selection task to highlight what attention adds when transforming embeddings: although feedforward networks are universal approximators, far more parameters are required to pick out relevant observations without attention.

\subsection{Attention as Nonparametric Kernel Smoothing}\label{sec:kernel}

In classical nonparametric regression, we observe covariate-response pairs $\{(\mathbf{t}_j, \mathbf{y}_j)\}_{j=1}^n$ and want to estimate the conditional expectation $\mu(\mathbf{t}) = \E[\mathbf{Y} \mid \mathbf{T} = \mathbf{t}]$ without assuming linearity. The \emph{Nadaraya--Watson kernel regression estimator} \citep{nadaraya1964estimating,watson1964smooth} estimates $\mu(\mathbf{t})$ by a locally weighted average of the observed responses \citep[see also][Chapter~6]{hastie2009elements},
\[
  \widehat{\mu}(\mathbf{t})
  = \sum_{j=1}^n w_j(\mathbf{t})\,\mathbf{y}_j,
  \qquad
  w_j(\mathbf{t}) = \frac{\mathcal{K}_b(\mathbf{t}, \mathbf{t}_j)}{\sum_{r=1}^n \mathcal{K}_b(\mathbf{t}, \mathbf{t}_r)},
\]
where $\mathcal{K}_b(\mathbf{t}, \mathbf{t}_j) \ge 0$ is a kernel with bandwidth $b > 0$ measuring proximity between $\mathbf{t}$ and $\mathbf{t}_j$.

Now compare $\widehat{\mu}(\mathbf{t})$ with a single head of scaled dot-product attention \eqref{eq:sdp_attn} at position $i$:
\[
  \mathbf{z}_i = \sum_{j \in \mathcal{J}_i} a_{ij}\mathbf{v}_j,
  \qquad
  a_{ij} = \frac{\exp(\mathbf{q}_i^\top \mathbf{k}_j / \sqrt{d_{\mathrm{k}}})}{\sum_{r \in \mathcal{J}_i} \exp(\mathbf{q}_i^\top \mathbf{k}_r / \sqrt{d_{\mathrm{k}}})}.
\]
Both operations form a normalized similarity-weighted average \citep{tsai2019transformer,zhang2023dive}. The queries $\mathbf{q}_i$ play the role of the evaluation points $\mathbf{t}$ in the regression function, the keys $\mathbf{k}_j$ play the role of design points $\mathbf{t}_j$ in the training data, and values $\mathbf{v}_j$ play the role of responses $\mathbf{y}_j$. To make the kernel connection exact \citep{choromanski2021rethinking,song2021implicit}, write $\|\mathbf{q}_i - \mathbf{k}_j\|_2^2 = \|\mathbf{q}_i\|_2^2 + \|\mathbf{k}_j\|_2^2 - 2\mathbf{q}_i^\top \mathbf{k}_j$ and set $b^2 = \sqrt{d_{\mathrm{k}}}$. Then $\exp(\mathbf{q}_i^\top \mathbf{k}_j / b^2) = \exp(\|\mathbf{q}_i\|_2^2 / 2b^2)\exp(\|\mathbf{k}_j\|_2^2 / 2b^2)\exp(-\|\mathbf{q}_i - \mathbf{k}_j\|_2^2 / 2b^2)$. The factor $\exp(\|\mathbf{q}_i\|_2^2 / 2b^2)$ does not depend on $j$ and cancels, which yields
\begin{equation}\label{eq:nw_identity}
  a_{ij}
  = \frac{\exp\!\bigl(\|\mathbf{k}_j\|_2^2 / (2b^2)\bigr)\exp\!\bigl(-\|\mathbf{q}_i - \mathbf{k}_j\|_2^2 / (2b^2)\bigr)}
         {\sum_{r \in \mathcal{J}_i} \exp\!\bigl(\|\mathbf{k}_r\|_2^2 / (2b^2)\bigr)\exp\!\bigl(-\|\mathbf{q}_i - \mathbf{k}_r\|_2^2 / (2b^2)\bigr)},
  \qquad j \in \mathcal{J}_i.
\end{equation}
Observe that when all the visible keys have equal Euclidean norm $\|\mathbf{k}_j\|_2$, the factors $\exp(\|\mathbf{k}_j\|_2^2 / 2b^2)$ also cancel and \eqref{eq:nw_identity} reduces identically to Nadaraya--Watson regression with an isotropic Gaussian kernel of bandwidth $b = d_{\mathrm{k}}^{1/4}$. 

Several lines of research build on this kernel perspective. \citet{tsai2019transformer} note that standard dot-product attention uses an asymmetric exponential kernel over content and position representations, and they study symmetric product kernels as alternatives. \citet{choromanski2021rethinking} approximate the exponential kernel by an inner product of positive random feature maps $\bm{\phi}(\mathbf{q}_i)^\top \bm{\phi}(\mathbf{k}_j)$, which lets the matrix product $\mathbf{A}\mathbf{V}$ be regrouped so computation scales linearly rather than quadratically in $n$. From a parametric angle, for fixed keys $\{\mathbf{k}_j\}_{j \in \mathcal{J}_i}$, the weights $a_{ij} = \exp(\bm{\eta}_i^\top \mathbf{k}_j - \psi_i(\bm{\eta}_i))$ with natural parameter $\bm{\eta}_i = \mathbf{q}_i / \sqrt{d_{\mathrm{k}}}$ and log-partition function $\psi_i(\bm{\eta}) = \log \sum_{r \in \mathcal{J}_i} \exp(\bm{\eta}^\top \mathbf{k}_r)$ form a discrete exponential family over visible indices $j \in \mathcal{J}_i$ with sufficient statistic $\mathbf{k}_j$ (see \citealp{brown1986fundamentals,wainwright2008graphical} for background on exponential families). At the observation level, \citet{wibisono2025exponential} model each observation conditionally on its context using an exponential-family distribution whose natural parameter is computed by an attention mechanism.

\subsection{Attention as Selection: A Comparison with Multilayer Perceptrons}\label{sec:selection}

In Subsection~\ref{sec:kernel}, we viewed a single attention head as a kernel smoother. When the bandwidth of the kernel is narrow, the weights concentrate on one or a few positions, turning smoothing into \emph{selection} (similar to retrieving the subject noun in the Supplementary Material Section~\ref{supp:worked_example}). Because a wide enough multilayer perceptron (MLP) can approximate any continuous function on a bounded set \citep{goodfellow2016deep}, we could in principle stack the $n$ rows of $\mathbf{X} \in \R^{n \times d}$ into $\mathrm{vec}(\mathbf{X}) = (\mathbf{x}_1^\top, \dots, \mathbf{x}_n^\top)^\top \in \R^{n d}$ and apply an MLP directly. On sparse selection and averaging tasks, however, \citet{sanford2023representational} and \citet{wang2024transformers} prove that far fewer parameters are required with attention than with a fully connected network applied to $\mathrm{vec}(\mathbf{X})$ as $n$ grows.

To see why in a minimal regression problem adapted from their analyses, suppose we observe $n \ge 2$ independent standard normal vectors $\mathbf{c}_1, \dots, \mathbf{c}_n \in \R^{d_0}$ together with an independent index $j^\star$ drawn uniformly from $[n]$, and the goal is to recover the marked vector $\mathbf{c}_{j^\star} \in \R^{d_0}$. Collecting the $n$ observations in $\mathbf{X} \in \R^{n \times d}$ with $d = d_0 + 2$, we define row $j$ and the mean squared error of any predictor $f : \R^{n \times d} \to \R^{d_0}$ by
\begin{equation}\label{eq:selection_rows}
  \mathbf{x}_j^\top = \bigl(\mathbf{c}_j^\top,\; \Ind(j = j^\star),\; 1\bigr) \in \R^{1 \times d} \quad (j \in [n]),
  \qquad
  \mathrm{MSE}(f) = \frac{1}{d_0}\,\E\bigl[\|f(\mathbf{X}) - \mathbf{c}_{j^\star}\|_2^2\bigr].
\end{equation}

We compare two predictors on $\mathbf{X}$ (derivations appear in Supplementary Material Section~\ref{supp:selection_proof}). First, in a single unmasked self-attention head (Definition~\ref{def:single_head_self}) with $d_{\mathrm{k}} = 1$ and $d_{\mathrm{v}} = d_0$, we set $\bm{\Theta}_{\mathrm{q}}, \bm{\Theta}_{\mathrm{k}} \in \R^{d \times 1}$ and $\bm{\Theta}_{\mathrm{v}} \in \R^{d \times d_0}$ so that $q_i = 1$, $k_j = \kappa\,\Ind(j = j^\star)$ for $\kappa \ge 0$, and $\mathbf{v}_j = \mathbf{c}_j$, which uses $2d + d d_0 = d^2$ scalar parameters for every $n$. Second, we consider any MLP of arbitrary depth applied to $\mathrm{vec}(\mathbf{X})$, which is written as $f(\mathbf{X}) = g\bigl(\bm{\Theta}_{\mathrm{mlp}}^\top \mathrm{vec}(\mathbf{X})\bigr)$ with first-layer weight matrix $\bm{\Theta}_{\mathrm{mlp}} \in \R^{n d \times d_{\mathrm{mlp}}}$ of width $d_{\mathrm{mlp}} \ge 1$ and arbitrary subsequent layers $g : \R^{d_{\mathrm{mlp}}} \to \R^{d_0}$. Their prediction errors satisfy
\begin{align}
  \mathrm{MSE}(\mathbf{z}_i)
  &= \frac{n(n - 1)}{(e^{\kappa} + n - 1)^2} \le n^2 e^{-2\kappa}
  && \text{(single-head attention, $d^2$ parameters)}, \label{eq:selection_mse} \\
  \mathrm{MSE}(f)
  &\ge 1 - \frac{d_{\mathrm{mlp}}}{n d_0}
  && \text{(any MLP of first-layer width $d_{\mathrm{mlp}}$)}. \label{eq:mlp_selection_bound}
\end{align}
In \eqref{eq:selection_mse}, any $\kappa \ge \log(n/\zeta)$ gives $\mathrm{MSE}(\mathbf{z}_i) \le \zeta^2$ at every sequence length $n$ using the same $d^2$ parameters. In \eqref{eq:mlp_selection_bound}, because the $n d_0$ content entries are multiplied by a fixed matrix before $j^\star$ is read, $d_{\mathrm{mlp}}$ fixed linear combinations retain at most $d_{\mathrm{mlp}}$ of their $n d_0$ units of variance. To reach $\mathrm{MSE}(f) \le 1/2$, we therefore need $d_{\mathrm{mlp}} \ge n d_0 / 2$ and at least $\frac{1}{2} n^2 d_0(d_0 + 2)$ first-layer parameters. With width $d_{\mathrm{mlp}} = 2 n d_0$, arbitrarily small error can also be attained with a ReLU MLP, so the gap is one of parameter cost rather than expressivity: in an MLP, separate hidden units must be allocated for every position that might be requested, whereas in attention a single shared projection is applied to every row and the weights are computed from the input.

Taken together, in Subsections~\ref{sec:kernel} and~\ref{sec:selection} we examined two complementary views of attention: smoothing across visible observations by learned similarity, and selecting relevant observations without the parameter growth required by a fully connected network as $n$ increases. In Section~\ref{sec:discussion}, we conclude with practical trade-offs and open directions for statistical research.

\section{Discussion}\label{sec:discussion}

In this review, we focused on specifying a basic transformer as a composition of three maps: an input embedding $E_{\theta,n}$ from $n$ observations to $\R^{n \times d}$, an embedding transformation $F_{\theta,n}$ consisting of $L$ transformer blocks, and an output emission $R_{\theta,n}$ to the prediction space $\mathcal{Y}$. In many applications, we can use the same embedding transformation $F_{\theta,n}$ across text, images, and other modalities while changing only the input embedding and output emission.

In practice, this flexibility comes with statistical and computational trade-offs. Because few structural restrictions are imposed on pairwise interactions across positions and $O(Ld^2)$ parameters must be estimated, we typically need larger sample sizes when training a transformer from scratch than when fitting models with stronger domain assumptions, such as convolutional networks on smaller image datasets \citep{dosovitskiy2021image}. On medium-sized tabular datasets, tree-based ensembles often achieve higher accuracy than transformers trained from scratch \citep{grinsztajn2022why}, and simple linear models match transformer architectures on several time-series forecasting benchmarks \citep{zeng2023transformers}. Computationally, the cost of exact pairwise attention grows as $O(n^2 d)$ in the sequence length $n$, so exact evaluation becomes expensive on very long sequences without structured approximations \citep{tay2023efficient}. We view these statistical and computational costs as a core challenge for future research. How to improve sample efficiency when data are limited, and how to reduce the quadratic dependence on $n$ without sacrificing accuracy, remain open questions. Because both questions turn on how structural restrictions in a high-dimensional model class trade off approximation error, estimation variance, and computation, statisticians are well positioned to contribute.

Whereas the trade-offs above concern training a transformer from scratch, in practice one often starts from a pretrained model because large datasets and substantial computation are needed for pretraining. Several further statistical challenges arise when we adapt a pretrained transformer to small domain samples, update it on arriving data streams, or refine it using preference data.

First, to adapt a pretrained transformer to a domain with limited data, practitioners often restrict fine-tuning updates to low-rank perturbations of the weight matrices, as in LoRA \citep{hu2022lora}. Despite their empirical success, little is understood theoretically about when low-rank updates suffice, how to choose tuning quantities such as the rank in a principled way, or what adaptation procedures are most statistically efficient. Because the goal in small-sample adaptation is to borrow strength from a pretrained fit when the target sample size is much smaller than $|\theta|$, these questions lie close to statistical theory for high-dimensional estimation and transfer learning. A related challenge is \emph{continual learning}, where new data arrive sequentially over time and the underlying distribution may shift. Full retraining from scratch is prohibitively expensive, yet if we simply continue gradient updates on new data, accuracy on earlier domains often drops sharply (\emph{catastrophic forgetting}; \citealp{kirkpatrick2017overcoming}). How to update a fitted transformer sequentially under nonstationarity remains an open problem well suited to statisticians, because one must model how the data distribution evolves over time and quantify the trade-off between retaining information from past samples and adapting to new ones.

Finally, beyond the maximum likelihood objectives of Section~\ref{sec:training}, pretrained generative transformers are often updated further in \emph{post-training} using preference data and reinforcement learning \citep{sutton2018reinforcement,ouyang2022training}. Rather than fitting $\theta$ solely to observed outputs, practitioners collect pairwise or listwise preference comparisons among candidate outputs and adjust the weights through ranking likelihoods such as the Bradley--Terry model \citep{bradley1952rank,rafailov2023direct} or objectives that maximize expected reward. How to design informative preference comparisons efficiently, how misspecification of the ranking model affects the fitted transformer, and how estimation error in a learned reward propagates into $\hat{\theta}$ remain open statistical questions.

We hope this review will be an accessible starting point for statistical research on these problems.

\if1\anon
\section*{Acknowledgements}\label{sec:acknowledgements}
ET acknowledges funding support from the Warren Alpert Foundation and the Croucher Foundation. ET consults for Longitude Labs. BEE was funded in part by grants from the Parker Institute for Cancer Immunology (PICI), the Chan-Zuckerberg Institute (CZI), NIH NHGRI R01 HG012967, and NIH NHGRI R01 HG013736. BEE is a CIFAR Fellow in the Multiscale Human Program. BEE is on the Scientific Advisory Board for ArrePath Inc and Freenome; she consults for Neumora.
\fi

\section*{AI Use Disclosure}\label{sec:ai_disclosure}
AI tools (ChatGPT 6.2 and 6.3 Astra, Claude Fable 5.2 and Opus 5.5, Gemini Carbon and Neon) assisted with coding, streamlining figures, refining and proof-reading the text, as well as the checking of mathematical statements. The authors are responsible for the content of this manuscript.

\section*{Data Availability Statement}\label{sec:data}
No external datasets were generated or analyzed in this review.  

\phantomsection\label{supplementary-material}
\bigskip
\begin{center}
  {\large\bf SUPPLEMENTARY MATERIAL}
\end{center}

\begin{description}
  \item[Online Supplement (Sections~\ref{supp:notation} to~\ref{supp:selection_proof}):] Appended below. Section~\ref{supp:notation} contains a summary notation table and a comparison of row-versus-column matrix conventions. Section~\ref{supp:dl_foundations} contains background on feedforward neural networks and stochastic gradient optimization, Section~\ref{supp:tokens_pos} contains details on subword tokenization, positional encodings, and padding masks, and Section~\ref{supp:param_cost} contains the parameter count and computational cost of the basic transformer. In Section~\ref{supp:worked_example}, we walk through a complete numerical example of the basic transformer from input embeddings to sequence likelihoods and generation, and Section~\ref{supp:selection_proof} contains derivations for the selection comparison in Subsection~\ref{sec:selection}.
\end{description}

\bibliography{references}

\clearpage
\setcounter{section}{0}
\setcounter{table}{0}
\setcounter{figure}{0}
\setcounter{equation}{0}
\renewcommand{\thesection}{S\arabic{section}}
\renewcommand{\theHsection}{supp.\arabic{section}}
\renewcommand{\theHfigure}{supp.\arabic{figure}}
\renewcommand{\theHtable}{supp.\arabic{table}}
\renewcommand{\theHequation}{supp.\arabic{equation}}
\renewcommand{\thesubsection}{S\arabic{section}.\arabic{subsection}}
\renewcommand{\thetable}{S\arabic{table}}
\renewcommand{\thefigure}{S\arabic{figure}}
\renewcommand{\theequation}{S\arabic{equation}}

\begin{center}
  {\Large\bf Supplementary Material for ``Attention: Demystifying the Foundations of Transformers for Statisticians and Data Scientists''}
\end{center}
\medskip

\section{Summary of Notation}\label{supp:notation}

In Table~\ref{tab:supp_notation}, we summarize the main symbols used throughout the article. Learnable weight matrices are written with bold capital $\bm{\Theta}$, and learnable parameter vectors include the normalization gain and shift $\bm{\gamma}, \bm{\beta}$, the bias vectors $\bm{\alpha}_1, \bm{\alpha}_2$, and the position vectors $\pos(i)$ when learned, with $\theta \in \Omega$ denoting the combined parameter vector. Observed data and intermediate quantities are written with Latin letters (such as $\mathbf{X}$, $\mathbf{A}$, and $\mathbf{H}$), apart from standard statistical symbols such as the output scores $\bm{\Lambda}$ (the logits of Subsection~\ref{sec:families}), a natural parameter $\bm{\eta}$, and row variance $\widehat{\sigma}^2$.

\begin{table}[htbp]
  \centering
  \begingroup\spacingset{1.0}
  \caption{\label{tab:supp_notation}Summary of main notation used in the article.}
  \footnotesize
  \setlength{\tabcolsep}{4.5pt}
  \renewcommand{\arraystretch}{0.96}
  \begin{tabularx}{\textwidth}{@{}l l >{\raggedright\arraybackslash}X@{}}
    \toprule
    Symbol & Space or Type & Meaning \\
    \midrule
    $\mathcal{X},\; \mathcal{Y}$ & Sets & Single-observation input space and output emission space \\
    $\mathcal{V},\; |\mathcal{V}|$ & Finite set, $\mathbb{N}$ & Discrete token vocabulary (including $\BOS, \EOS$) and size \\
    $[m],\; \Delta_m,\; \Delta(\mathcal{V})$ & Sets & Index set $\{1,\dots,m\}$, probability simplex on $m$ categories, and distributions on $\mathcal{V}$ \\
    $n,\; m,\; N,\; n_{\mathrm{seq}}$ & $\mathbb{N},\; n \le N$ & Sequence length ($m$ source), max context length, sample size \\
    $s,\; \tilde{s}$ & $\mathcal{V}^n$ & Token sequence and right-shifted input $(\BOS, s_1, \dots, s_{n-1})$ \\
    $\mathbf{e}_v,\; \pos(i)$ & $\{0,1\}^{|\mathcal{V}|},\; \R^d$ & Standard basis vector for token $v$ and position-$i$ vector \\
    $d,\; d_{\mathrm{k}},\; d_{\mathrm{v}},\; d_{\mathrm{f}}$ & $\mathbb{N}$ & Embedding, query/key, value, and $\NN$ hidden widths \\
    $H,\; L$ & $\mathbb{N}$ & Head count ($d_{\mathrm{k}}=d_{\mathrm{v}}=d/H$) and number of blocks composed in $F_{\theta,n}$ \\
    $\Omega,\; \theta$ & $\R^{|\theta|},\; \theta \in \Omega$ & Parameter space and combined parameter vector of length $|\theta|$ \\
    $E_{\theta,n},\; F_{\theta,n},\; R_{\theta,n}$ & Maps & Input embedding ($\mathbf{X}_{\mathrm{tok}}(s)+\mathbf{X}_{\mathrm{pos},n}$), transformation, emission \\
    $\mathbf{X} \in \R^{n \times d}$ & Matrix & Representation matrix; row $i$ is $\mathbf{x}_i^\top \in \R^{1 \times d}$ \\
    $\mathbf{Q}, \mathbf{K}, \mathbf{V}$ & $\R^{n\times d_{\mathrm{k}}}$, $\R^{n\times d_{\mathrm{k}}}$, $\R^{n\times d_{\mathrm{v}}}$ & Query, key, and value matrices ($m$ key/value rows in cross-attn) \\
    $\mathbf{S},\; \mathbf{M},\; \mathbf{A}$ & $n \times n$ matrices & Scores $\mathbf{Q}\mathbf{K}^\top/\sqrt{d_{\mathrm{k}}}$, mask in $\{0,-\infty\}^{n\times n}$, weights in $[0,1]^{n\times n}$ \\
    $\Mc \in \{0,-\infty\}^{n \times n}$ & Matrix & Causal mask ($M^{\mathrm{c}}_{ij} = 0$ if $j \le i$, and $-\infty$ if $j > i$) \\
    $\mathcal{J}_i$ & $\subseteq [n]$ & Visible index set $\{j : M_{ij} = 0\}$ for position $i$ \\
    $\mathbf{Z} = \mathbf{A}\mathbf{V}$ & $\R^{n \times d_{\mathrm{v}}}$ & Single-head attention output; row $i$ is $\mathbf{z}_i^\top$ \\
    $\mathbf{U}^{(\ell)},\; \mathbf{W}^{(\ell)}$ & $\R^{n \times d}$ & Intermediate post-attention representations inside block $\ell$ \\
    $\att_{\mathbf{M}}, \satt_{\mathbf{M}}, \catt_{\mathbf{M}}$ & Attention maps & Scaled dot-product, multi-head self-, and multi-head cross-attention \\
    $\bm{\Theta}_{\mathrm{q}}, \bm{\Theta}_{\mathrm{k}}, \bm{\Theta}_{\mathrm{v}}, \bm{\Theta}_{\mathrm{o}}$ & Weight matrices & Query, key, value, and multi-head output projection matrices \\
    $\NN;\; \bm{\Theta}_1, \bm{\alpha}_1, \bm{\Theta}_2, \bm{\alpha}_2$ & Map, parameters & Position-wise ReLU feedforward neural network and parameters \\
    $\LN;\; \bm{\gamma}, \bm{\beta}, \epsilon$ & Map, $\R^d, \R^d, \R_{>0}$ & Layer normalization with gain $\bm{\gamma}$, shift $\bm{\beta}$, and $\epsilon=10^{-5}$ \\
    $\bm{\Theta}_{\mathrm{e}}, \bm{\Theta}_{\mathrm{in}}, \bm{\Theta}_{\mathrm{u}}$ & Weight matrices & Token ($\R^{|\mathcal{V}|\times d}$), continuous ($\R^{d_0\times d}$), and unembedding ($\R^{d\times |\mathcal{V}|}$) matrices \\
    $\mathbf{H},\; \bm{\Lambda},\; \mathbf{P}$ & $\R^{n\times d}$, $\R^{n\times |\mathcal{V}|}$, $\Delta(\mathcal{V})^n$ & Final representations, logits $\mathbf{H}\bm{\Theta}_{\mathrm{u}}$, probabilities $\smaxrow(\bm{\Lambda})$ \\
    $\Enc_{\theta,n}, \Dec_{\theta,n}, \EncDec_{\theta,m,n}, q_{\theta,n}$ & Maps, PMF & Encoder, causal decoder, encoder-decoder, sequence distribution \\
    $\tau,\; b$ & $\R_{>0},\; \R_{>0}$ & Decoding temperature and kernel bandwidth \\
    \bottomrule
  \end{tabularx}
  \endgroup
\end{table}

\paragraph*{Row Versus Column Conventions in Other Texts.}
Following standard statistical convention for data matrices, we stack $n$ representation vectors as rows of $\mathbf{X} \in \R^{n \times d}$ and multiply by weight matrices on the right, as in \citet{vaswani2017attention}, \citet{xiao2023introduction}, and \citet{bishop2024deep}. Several other references, including \citet{phuong2022formal}, \citet{turner2023introduction}, and \citet{lai2024attention}, instead stack representation vectors as columns of $\mathbf{X}_{\mathrm{col}} = \mathbf{X}^\top \in \R^{d \times n}$ and multiply by transposed weight matrices $\mathbf{W}_{\mathrm{q}} = \bm{\Theta}_{\mathrm{q}}^\top$ on the left. Under that column convention, $\mathbf{Q}_{\mathrm{col}} = \mathbf{W}_{\mathrm{q}}\mathbf{X}_{\mathrm{col}} = \mathbf{Q}^\top$, and columnwise softmax is applied to $\mathbf{K}_{\mathrm{col}}^\top \mathbf{Q}_{\mathrm{col}} / \sqrt{d_{\mathrm{k}}} = \mathbf{S}^\top$, so the resulting output vectors are identical up to matrix transposition.

\section{Background on Neural Networks and Gradient-Based Optimization}\label{supp:dl_foundations}

In this section, we review the neural-network building blocks and optimization methods referenced in Sections~\ref{sec:architecture} and~\ref{sec:training} \citep{goodfellow2016deep,bottou2018optimization}.

\paragraph*{Feedforward Neural Networks and Standard Loss Functions.}
Under a multilayer perceptron (MLP) of depth $K$, an input vector $\mathbf{x}^{(0)} \in \R^{d_{\mathrm{in}}}$ is mapped to hidden representations $\mathbf{x}^{(1)}, \dots, \mathbf{x}^{(K)}$ through a sequence of affine transformations and entrywise nonlinear activations $\sigma : \R \to \R$:
\[
  \mathbf{x}^{(k)} = \sigma\!\bigl(\bm{\Theta}_{\mathrm{mlp}}^{(k)\top}\mathbf{x}^{(k-1)} + \bm{\alpha}_{\mathrm{mlp}}^{(k)}\bigr),
  \qquad k = 1, \dots, K,
\]
with $\sigma(t) = \max(0, t)$ for a ReLU network, and $\mathbf{x}^{(K)}$ is mapped to predictions through an affine output layer. For a real-valued response $y \in \R$, the squared-error loss $\frac{1}{2}(y - \hat{y})^2$ equals the negative log-likelihood under homoscedastic Gaussian errors up to a positive scale factor and an additive constant. For a categorical label $y \in [C]$ with logits $\bm{\lambda} \in \R^C$ and probabilities $\mathbf{p} = \smax(\bm{\lambda}) \in \Delta_C$, the cross-entropy loss $-\log p_y$ equals the multinomial logistic negative log-likelihood.

\paragraph*{Backpropagation, Minibatch Stochastic Gradient Descent, and AdamW.}
Given an empirical objective $\widehat{\mathcal{L}}(\theta) = n_{\mathrm{seq}}^{-1}\sum_{r=1}^{n_{\mathrm{seq}}} \mathcal{L}_{\mathrm{ex}}(\theta; z^{(r)})$ over per-example losses $\mathcal{L}_{\mathrm{ex}}$, we compute the exact gradient $\nabla_\theta \widehat{\mathcal{L}}(\theta)$ by reverse-mode automatic differentiation (\emph{backpropagation}; \citealp{rumelhart1986learning}). Intermediate activations are stored during the forward evaluation, and the chain rule is applied backward from the loss at a computational cost proportional to one forward evaluation. Because $n_{\mathrm{seq}}$ is typically large, in minibatch stochastic gradient descent \citep{robbins1951stochastic} we approximate the gradient at iteration $t = 1, 2, \dots$ (starting from $\theta_0 \in \Omega$) on a random subset $\mathcal{B}_t \subset [n_{\mathrm{seq}}]$:
\[
  \mathbf{g}_t = \frac{1}{|\mathcal{B}_t|}\sum_{r \in \mathcal{B}_t} \nabla_\theta \mathcal{L}_{\mathrm{ex}}(\theta_{t-1}; z^{(r)}).
\]
Transformers are commonly trained with \emph{Adam} \citep{kingma2015adam} or \emph{AdamW} \citep{loshchilov2019decoupled}, in which one maintains exponential moving averages $\mathbf{m}_t$ and $\mathbf{v}_{\mathrm{opt},t}$ of the gradient and its squared coordinates (initialized at $\mathbf{m}_0 = \mathbf{v}_{\mathrm{opt},0} = \mathbf{0}$ and often written $\mathbf{v}_t$ in optimization texts) with decay rates $\rho_1, \rho_2 \in (0,1)$ (often denoted $\beta_1, \beta_2$, typically $\rho_1 = 0.9$ and $\rho_2 \in \{0.95, 0.999\}$):
\begin{align*}
  \mathbf{m}_t &= \rho_1 \mathbf{m}_{t-1} + (1 - \rho_1)\mathbf{g}_t, &
  \mathbf{v}_{\mathrm{opt},t} &= \rho_2 \mathbf{v}_{\mathrm{opt},t-1} + (1 - \rho_2)(\mathbf{g}_t \odot \mathbf{g}_t), \\
  \widehat{\mathbf{m}}_t &= \frac{\mathbf{m}_t}{1 - \rho_1^t}, &
  \widehat{\mathbf{v}}_{\mathrm{opt},t} &= \frac{\mathbf{v}_{\mathrm{opt},t}}{1 - \rho_2^t}, \\
  \theta_t &= (1 - \eta_t \lambda_{\mathrm{wd}})\theta_{t-1} - \eta_t \frac{\widehat{\mathbf{m}}_t}{\sqrt{\widehat{\mathbf{v}}_{\mathrm{opt},t}} + \epsilon_{\mathrm{opt}}},
\end{align*}
where the square root and vector division are taken entrywise, $\eta_t > 0$ is the step size (learning rate), $\lambda_{\mathrm{wd}} \ge 0$ is the decoupled weight-decay coefficient ($\lambda_{\mathrm{wd}} = 0$ gives Adam), and $\epsilon_{\mathrm{opt}} > 0$ is a small constant (such as $10^{-8}$) added to avoid division by zero. Step sizes are usually increased linearly over a short initial warmup period and then decayed gradually (for example by a cosine or inverse-square-root schedule).

\paragraph*{Dropout and Label Smoothing.}
Two additional regularization techniques are often used during transformer training. Under \emph{inverted dropout} \citep{srivastava2014dropout}, each coordinate of an intermediate vector $\mathbf{u}$ is independently set to zero during training with probability $p_{\mathrm{drop}} \in [0,1)$, and the remaining coordinates are rescaled by $(1 - p_{\mathrm{drop}})^{-1}$ so that $\E[\mathbf{u}_{\mathrm{drop}} \mid \mathbf{u}] = \mathbf{u}$; dropout is turned off at evaluation time. Under \emph{label smoothing} \citep{szegedy2016rethinking}, we replace the one-hot target $\mathbf{e}_y$ in the cross-entropy loss with $(1 - \alpha_{\mathrm{ls}})\mathbf{e}_y + \alpha_{\mathrm{ls}} \mathbf{u}_{\mathcal{V}}$ for a small $\alpha_{\mathrm{ls}} \in (0,1)$, where $\mathbf{u}_{\mathcal{V}} = |\mathcal{V}|^{-1}\mathbf{1}_{|\mathcal{V}|}$ is the uniform distribution on $\mathcal{V}$. Up to an additive constant independent of $\theta$, the resulting loss equals $(1-\alpha_{\mathrm{ls}})(-\log p_y) + \alpha_{\mathrm{ls}}\,\KL(\mathbf{u}_{\mathcal{V}} \| \mathbf{p})$, so a penalty is incurred whenever near-zero probabilities are assigned to non-target tokens.

\section{Tokenization, Positional Encodings, and Padding Masks}\label{supp:tokens_pos}

In this section, we provide details on the text preprocessing, positional encoding formulas, and batch padding masks referenced in Sections~\ref{sec:attention} and~\ref{sec:architecture}.

\paragraph*{Subword Tokenization.}
Before a text transformer is trained, raw strings are converted into integer sequences in $\mathcal{V}^n$ by a deterministic \emph{tokenizer}. Character-level vocabularies lead to very long sequences $n$ (and hence higher $O(n^2 d)$ attention cost), whereas unseen words cannot be represented directly in a fixed word-level vocabulary. Practitioners therefore construct a finite vocabulary of \emph{subword} units, typically of size $|\mathcal{V}|$ between $30{,}000$ and $200{,}000$. In \emph{byte-pair encoding} (BPE; \citealp{gage1994new,sennrich2016neural}), one starts from individual characters or bytes and iteratively merges the most frequent adjacent pair in a training corpus until $|\mathcal{V}|$ reaches a target size. In related algorithms, pairs are merged according to the likelihood gain under a unigram model (\emph{WordPiece}; \citealp{schuster2012japanese,devlin2019bert}), or a candidate vocabulary is pruned under a unigram language model via expectation-maximization \citep{kudo2018subword}.

\paragraph*{Positional Encoding Formulas.}
Three positional schemes appear most frequently in the literature \citep{dufter2022position}:
\begin{enumerate}
  \item \emph{Fixed sinusoidal encodings} \citep{vaswani2017attention}: for position $i \in [N]$ and even $d$, coordinate pairs $r \in \{0, \dots, d/2 - 1\}$ are defined deterministically as
  \[
    \pos(i)_{2r+1} = \sin\!\left(\frac{i}{10000^{2r/d}}\right),
    \qquad
    \pos(i)_{2r+2} = \cos\!\left(\frac{i}{10000^{2r/d}}\right).
  \]
  By the angle-addition identities for sine and cosine, for any fixed integer offset $k$, $\pos(i + k)$ is an orthogonal linear transformation of $\pos(i)$ that depends on $k$ but not on $i$.
  \item \emph{Learned absolute position embeddings} \citep{radford2018improving,devlin2019bert}: $\mathbf{X}_{\mathrm{pos},N} \in \R^{N \times d}$ is treated as a matrix of trainable parameters whose $i$-th row is $\pos(i)^\top$ for $i \in [N]$.
  \item \emph{Relative and rotary schemes} \citep{shaw2018self,su2024roformer}: relative position information is incorporated directly into the attention scores rather than added through $\pos(i)$ at the input. In \emph{rotary position embedding} (RoPE; \citealp{su2024roformer}), each coordinate pair $(2r+1, 2r+2)$ of $\mathbf{q}_i$ and $\mathbf{k}_j$ is rotated by angles $i\omega_r$ and $j\omega_r$ with $\omega_r = 10000^{-2r/d_{\mathrm{k}}}$. Because orthogonal rotations satisfy $(\mathbf{R}_{i}\mathbf{q}_i)^\top (\mathbf{R}_{j}\mathbf{k}_j) = \mathbf{q}_i^\top \mathbf{R}_{j - i}\mathbf{k}_j$, the resulting attention score depends on positions $i$ and $j$ only through their relative displacement $j - i$.
\end{enumerate}

\paragraph*{Padding Masks Versus Loss Masks in Batched Training.}
To process a batch of $B$ sequences of unequal true lengths $n_1, \dots, n_B \le N$ in a single array on parallel hardware, shorter sequences are padded on the right with a designated token $\PAD \in \mathcal{V}$ up to a shared batch length $n' \in [\max_{r \in [B]} n_r,\, N]$. We use two masks so that padding tokens do not affect valid representations or parameter updates. First, in bidirectional or cross-attention models, we define the \emph{attention mask} for sequence $r \in [B]$ by setting $M_{ij}^{(r)} = -\infty$ for $j > n_r$ and $M_{ij}^{(r)} = 0$ for $j \le n_r$ (at least one column $j \le n_r$ has $M_{ij}^{(r)} = 0$ in every row $i \in [n']$, including padded rows $i > n_r$, so every softmax row remains well defined). Under causal masking $\Mc$ with right padding, all columns $j > i$ (and hence all $j > n_r$) are already masked in valid rows $i \le n_r$, so no separate attention mask is needed. Second, we multiply each log-likelihood term in \eqref{eq:nll} by the binary \emph{loss mask} $\Ind(i \le n_r)$ and normalize by $\sum_{r=1}^B n_r$, so padded positions contribute zero to the objective and its gradient.

\section{Parameter Count and Computational Cost}\label{supp:param_cost}

In this section, we count the scalar parameters and floating-point operations of the basic transformer from Section~\ref{sec:architecture}. For the decoder-only specification $\Dec_{\theta,n}$ in Subsections~\ref{sec:sublayers} and~\ref{sec:families} with $d_{\mathrm{k}} = d_{\mathrm{v}} = d/H$, $d_{\mathrm{f}} = 4d$, bias-free attention projections, learned position vectors $\pos(1), \dots, \pos(N)$, and untied $\bm{\Theta}_{\mathrm{e}}$ and $\bm{\Theta}_{\mathrm{u}}$, each block contains $4d^2$ attention parameters, $2dd_{\mathrm{f}} + d_{\mathrm{f}} + d = 8d^2 + 5d$ feedforward neural network parameters, and $4d$ normalization parameters, for $12d^2 + 9d$ parameters per block. Across $L$ blocks, together with the final layer normalization $\LN$ ($2d$), the embedding and unembedding matrices ($2|\mathcal{V}|d$), and the learned position matrix ($Nd$, omitted if fixed), the total parameter count is
\begin{equation}\label{eq:param_count}
  |\theta| = L(12d^2 + 9d) + 2d + 2|\mathcal{V}|d + Nd \approx 12 L d^2 + 2|\mathcal{V}|d.
\end{equation}
When $Ld$ is large relative to $|\mathcal{V}|$, the $12Ld^2$ term dominates, with one-third of those parameters in attention ($4Ld^2$) and two-thirds in the feedforward neural networks ($8Ld^2$). In a single forward evaluation on a sequence of length $n$, we use $O(L n d^2)$ floating-point operations for the linear projections and feedforward neural networks across the $L$ blocks, $O(L n^2 d)$ operations for the matrix products $\mathbf{Q}^{(h)}(\mathbf{K}^{(h)})^\top$ and $\mathbf{A}^{(h)}\mathbf{V}^{(h)}$, and $O(n d |\mathcal{V}|)$ operations for the output logits $\mathbf{H}\bm{\Theta}_{\mathrm{u}}$. The total computational cost is therefore $O(L(n^2 d + n d^2) + n d |\mathcal{V}|)$, which grows quadratically in $n$ once $n$ exceeds $d$. Various structured approximations to the attention map have been proposed to reduce this quadratic cost in $n$ \citep{tay2023efficient}.

\section{An End-to-End Worked Example of the Basic Transformer}\label{supp:worked_example}

To see how the components of the basic transformer work together in numerical detail, we walk through one complete calculation from raw words to sequence probabilities. Consider two short English sentences of length $n = 3$, ``\texttt{birds often sing}'' and ``\texttt{bird often sings}.'' Suppose we observe the first two words and want to predict the third. Because both sentences have ``\texttt{often}'' in the second position, we cannot distinguish between the plural verb ``\texttt{sing}'' and the singular verb ``\texttt{sings}'' from the most recent word alone. To predict the third word accurately, we need two pieces of information from the preceding context: the adjacent word ``\texttt{often}'' indicates that a verb follows, and the first word indicates whether the subject noun is plural (``\texttt{birds}'') or singular (``\texttt{bird}'').

We evaluate the causal decoder $\Dec_{\theta,3}$ in \eqref{eq:decoder_map} step by step using small integer parameters that can be checked by hand. Let the vocabulary consist of six tokens,
\[
  \mathcal{V} = \bigl\{\BOS,\; \texttt{bird},\; \texttt{birds},\; \texttt{often},\; \texttt{sings},\; \texttt{sing}\bigr\},
\]
indexed from $1$ to $|\mathcal{V}| = 6$ in that order, with maximum context length $N = 3$. We set the embedding dimension to $d = 4$, and for the embedding transformation $F_{\theta,3}$ in \eqref{eq:body} we use $L = 1$ pre-norm transformer block \eqref{eq:prenorm} with $H = 2$ attention heads of width $d_{\mathrm{k}} = d_{\mathrm{v}} = d / H = 2$. We set the $\NN$ hidden width to $d_{\mathrm{f}} = 4$ and fix the layer-normalization parameters to $\bm{\gamma} = \mathbf{1}_4$, $\bm{\beta} = \mathbf{0}_4$, and $\epsilon = 10^{-5}$ in all three normalizations. Below we evaluate the full forward pass on $s = (\texttt{birds},\; \texttt{often},\; \texttt{sing})$. We then compare what changes when we replace ``\texttt{birds}'' with ``\texttt{bird}.''

\subsection{Right-Shifted Input and Input Embedding}

In autoregressive sequence modeling (Subsection~\ref{sec:mle}), we evaluate all three factors of the joint probability $p(s_1, s_2, s_3) = p(s_1)\,p(s_2 \mid s_1)\,p(s_3 \mid s_1, s_2)$ in \eqref{eq:chain_rule} in a single evaluation of $\Dec_{\theta,3}$. If $(s_1, s_2, s_3)$ were supplied directly as input, token $s_i$ would already be included in the input at row $i$, where its conditional distribution is computed. Instead, as in \eqref{eq:shifted}, we prepend the start symbol $\BOS$ and supply the right-shifted input sequence
\[
  \tilde{s} = (\BOS,\; \texttt{birds},\; \texttt{often}) \in \mathcal{V}^3,
\]
so that rows $1$, $2$, and $3$ of the output contain the conditional distributions for $s_1 = \texttt{birds}$, $s_2 = \texttt{often}$, and $s_3 = \texttt{sing}$.

Under the input embedding $E_{\theta,3}$ in \eqref{eq:discrete_adapter}, each token of $\tilde{s}$ is mapped to its corresponding row of $\bm{\Theta}_{\mathrm{e}} \in \R^{6 \times 4}$ and added to the positional matrix $\mathbf{X}_{\mathrm{pos},3} \in \R^{3 \times 4}$. To make every intermediate matrix interpretable, we assign a distinct role to each of the four coordinates of $\R^4$. Coordinate $1$ indicates a subject noun, and coordinate $2$ records grammatical number ($+1$ for plural, $-1$ for singular, and $0$ for number-neutral tokens). Coordinate $3$ indicates an adverbial modifier or verb cue, and coordinate $4$ records position relative to the start of the sequence. With these roles, we fix
\[
  \bm{\Theta}_{\mathrm{e}} =
  \begin{array}{l}
    \scriptstyle \BOS \\[-2pt]
    \scriptstyle \texttt{bird} \\[-2pt]
    \scriptstyle \texttt{birds} \\[-2pt]
    \scriptstyle \texttt{often} \\[-2pt]
    \scriptstyle \texttt{sings} \\[-2pt]
    \scriptstyle \texttt{sing}
  \end{array}
  \!\!\begin{bmatrix}
    0 &  0 & 0 & 1 \\
    1 & -1 & 0 & 0 \\
    1 &  1 & 0 & 0 \\
    0 &  0 & 1 & 0 \\
    0 & -1 & 1 & 0 \\
    0 &  1 & 1 & 0
  \end{bmatrix},
  \qquad
  \mathbf{X}_{\mathrm{pos},3} =
  \begin{array}{l}
    \scriptstyle i=1 \\[-2pt]
    \scriptstyle i=2 \\[-2pt]
    \scriptstyle i=3
  \end{array}
  \!\!\begin{bmatrix}
    0 & 0 & 0 &  1 \\
    0 & 0 & 0 &  0 \\
    0 & 0 & 0 & -1
  \end{bmatrix}.
\]
We select the rows for $\BOS$, $\texttt{birds}$, and $\texttt{often}$ from $\bm{\Theta}_{\mathrm{e}}$ and add $\mathbf{X}_{\mathrm{pos},3}$ to obtain the initial representation matrix
\[
  \mathbf{X}^{(0)} = E_{\theta,3}(\tilde{s}) = \mathbf{X}_{\mathrm{tok}}(\tilde{s}) + \mathbf{X}_{\mathrm{pos},3} =
  \begin{bmatrix}
    0 & 0 & 0 &  2 \\
    1 & 1 & 0 &  0 \\
    0 & 0 & 1 & -1
  \end{bmatrix}.
\]
In row $3$ of $\mathbf{X}^{(0)}$, which corresponds to $\tilde{s}_3 = \texttt{often}$, we have $(\mathbf{x}_3^{(0)})^\top = (0, 0, 1, -1)$. Coordinate $3$ indicates an adverb late in the sequence, whereas the grammatical-number entry in coordinate $2$ equals zero. Prior to the attention step, row $3$ contains no information about whether the subject at position $2$ is singular or plural.

\subsection{Pre-Norm and Two-Head Causal Self-Attention}

Inside the pre-norm transformer block \eqref{eq:prenorm}, we first standardize each row of $\mathbf{X}^{(0)}$ across its four coordinates via $\widetilde{\mathbf{X}} = \LN(\mathbf{X}^{(0)})$. Row $2$, $(1, 1, 0, 0)$, has row mean $\bar{x} = 0.5$ and row variance $\widehat{\sigma}^2 = 0.25$. In $\LN(\mathbf{X}^{(0)})$, we subtract $0.5$ from row $2$ and divide by $\sqrt{0.25 + 10^{-5}} \approx 0.5$ to obtain $(1, 1, -1, -1)$. Row $3$, $(0, 0, 1, -1)$, has mean $0$ and variance $0.5$, so after division by $\sqrt{0.5 + 10^{-5}} \approx 0.707$ its last two coordinates become $\pm 1.41$. Across all three rows (rounded to two decimal places in displays, with exact values carried through all products), we obtain
\[
  \widetilde{\mathbf{X}} = \LN(\mathbf{X}^{(0)}) \approx
  \begin{bmatrix}
    -0.58 & -0.58 & -0.58 &  1.73 \\
     1.00 &  1.00 & -1.00 & -1.00 \\
     0.00 &  0.00 &  1.41 & -1.41
  \end{bmatrix}.
\]

Next, we apply two causal attention heads in parallel to $\widetilde{\mathbf{X}}$, with Head $1$ configured to retrieve the subject's grammatical number and Head $2$ configured to retain the local modifier and position coordinates. We set their projection matrices in $\R^{4 \times 2}$ to
\[
  \bm{\Theta}_{\mathrm{q}}^{(1)} =
  \begin{bmatrix}
    0 & 0 \\
    0 & 0 \\
    1 & 0 \\
    0 & 0
  \end{bmatrix},
  \quad
  \bm{\Theta}_{\mathrm{k}}^{(1)} =
  \begin{bmatrix}
    1 & 0 \\
    0 & 0 \\
    0 & 0 \\
    0 & 0
  \end{bmatrix},
  \quad
  \bm{\Theta}_{\mathrm{v}}^{(1)} =
  \begin{bmatrix}
    1 & 0 \\
    0 & 2 \\
    0 & 0 \\
    0 & 0
  \end{bmatrix},
  \qquad
  \bm{\Theta}_{\mathrm{q}}^{(2)} = \bm{\Theta}_{\mathrm{k}}^{(2)} = \bm{\Theta}_{\mathrm{v}}^{(2)} =
  \begin{bmatrix}
    0 & 0 \\
    0 & 0 \\
    1 & 0 \\
    0 & 1
  \end{bmatrix}.
\]
In Head $1$, we project onto coordinate $3$ (the adverb indicator) for the queries, coordinate $1$ (the noun indicator) for the keys, and coordinates $1$ and $2$ (noun identity and twice the grammatical number) for the values. When we multiply $\widetilde{\mathbf{X}}$ on the right by these three matrices, we obtain
\[
  \mathbf{Q}^{(1)} \approx
  \begin{bmatrix}
    -0.58 & 0.00 \\
    -1.00 & 0.00 \\
     1.41 & 0.00
  \end{bmatrix},
  \qquad
  \mathbf{K}^{(1)} \approx
  \begin{bmatrix}
    -0.58 & 0.00 \\
     1.00 & 0.00 \\
     0.00 & 0.00
  \end{bmatrix},
  \qquad
  \mathbf{V}^{(1)} \approx
  \begin{bmatrix}
    -0.58 & -1.15 \\
     1.00 &  2.00 \\
     0.00 &  0.00
  \end{bmatrix}.
\]
Separate key and value projections play distinct roles here: row $2$ ($\texttt{birds}$) receives a large similarity score through its noun key $k_{2,1}^{(1)} = 1.00$, while its plural number entry $v_{2,2}^{(1)} = 2.00$ enters the weighted average.

We now compute the scaled score matrices $\mathbf{S}^{(h)} = \mathbf{Q}^{(h)}(\mathbf{K}^{(h)})^\top / \sqrt{2}$ in \eqref{eq:sdp_attn}, add the causal mask $\Mc$ (where entries with $j > i$ equal $-\infty$), and apply rowwise softmax to obtain $\mathbf{A}^{(1)}$ and $\mathbf{A}^{(2)}$:
\begin{gather*}
  \mathbf{S}^{(1)} + \Mc \approx
  \begin{bmatrix}
     0.24 & -\infty & -\infty \\
     0.41 & -0.71   & -\infty \\
    -0.58 &  1.00   &  0.00
  \end{bmatrix}, \\[4pt]
  \mathbf{A}^{(1)} \approx
  \begin{bmatrix}
    1.000 & 0     & 0     \\
    0.753 & 0.247 & 0     \\
    0.131 & 0.635 & 0.234
  \end{bmatrix},
  \qquad
  \mathbf{A}^{(2)} \approx
  \begin{bmatrix}
    1.000 & 0     & 0     \\
    0.097 & 0.903 & 0     \\
    0.006 & 0.056 & 0.939
  \end{bmatrix}.
\end{gather*}
Entries above the diagonal are exact structural zeros under $\Mc$, and all visible entries ($j \le i$) are positive weights that sum to one across each row. At row $3$ ($\texttt{often}$), all three positions are visible. In Head $1$, the scaled inner product between $\mathbf{q}_3^{(1)} \approx (1.41, 0)^\top$ and $\mathbf{k}_2^{(1)} = (1, 0)^\top$ equals $1.00$, so position $2$ ($\texttt{birds}$) receives weight $a_{32}^{(1)} = 0.635$ and the resulting weighted average is $(\mathbf{z}_3^{(1)})^\top = (0.56, 1.12)$. In Head $2$, $\mathbf{Q}^{(2)} = \mathbf{K}^{(2)} = \mathbf{V}^{(2)}$ contains coordinates $3$ and $4$ of $\widetilde{\mathbf{X}}$, so the self-similarity score is $s_{33}^{(2)} = 2.83$, position $3$ receives weight $a_{33}^{(2)} = 0.939$, and the head output is $(\mathbf{z}_3^{(2)})^\top = (1.27, -1.37)$.

To map both two-dimensional head outputs back into $\R^4$ via \eqref{eq:mha}, we concatenate $\mathbf{Z}^{(1)}$ and $\mathbf{Z}^{(2)}$ side by side and multiply by the output projection matrix $\bm{\Theta}_{\mathrm{o}} \in \R^{4 \times 4}$, partitioned into two $2 \times 4$ row blocks $\bm{\Theta}_{\mathrm{o}}^{(1)}$ and $\bm{\Theta}_{\mathrm{o}}^{(2)}$:
\begin{gather*}
  \bm{\Theta}_{\mathrm{o}}^{(1)} =
  \begin{bmatrix}
    0 & 0 & 0 & 0 \\
    0 & 1 & 0 & 0
  \end{bmatrix},
  \qquad
  \bm{\Theta}_{\mathrm{o}}^{(2)} =
  \begin{bmatrix}
    0 & 0 & 1 & 0 \\
    0 & 0 & 0 & 1
  \end{bmatrix}, \\[4pt]
  \satt_{\Mc}(\widetilde{\mathbf{X}})
  = \mathbf{Z}^{(1)}\bm{\Theta}_{\mathrm{o}}^{(1)} + \mathbf{Z}^{(2)}\bm{\Theta}_{\mathrm{o}}^{(2)} \approx
  \begin{bmatrix}
    0.00 & -1.15 & -0.58 &  1.73 \\
    0.00 & -0.38 & -0.96 & -0.73 \\
    0.00 &  1.12 &  1.27 & -1.37
  \end{bmatrix}.
\end{gather*}
Through $\bm{\Theta}_{\mathrm{o}}^{(1)}$ and $\bm{\Theta}_{\mathrm{o}}^{(2)}$, the retrieved grammatical number from Head $1$ is placed in coordinate $2$, and the local modifier and position entries from Head $2$ are placed in coordinates $3$ and $4$. We add this update back to $\mathbf{X}^{(0)}$ through the first residual connection to form
\[
  \mathbf{U}^{(1)} = \mathbf{X}^{(0)} + \satt_{\Mc}(\widetilde{\mathbf{X}}) \approx
  \begin{bmatrix}
    0.00 & -1.15 & -0.58 &  3.73 \\
    1.00 &  0.62 & -0.96 & -0.73 \\
    0.00 &  1.12 &  2.27 & -2.37
  \end{bmatrix}.
\]
Compare row $3$ of $\mathbf{U}^{(1)}$, $(0.00, 1.12, 2.27, -2.37)$, with row $3$ of $\mathbf{X}^{(0)}$, $(0, 0, 1, -1)$. After attention and the residual addition, row $3$ contains both the plural number retrieved from ``\texttt{birds}'' ($+1.12$ in coordinate $2$) and the local adverb entry from ``\texttt{often}'' ($+2.27$ in coordinate $3$).

\subsection{Nonlinear Interaction in the Feedforward Neural Network}

Although row $3$ of $\mathbf{U}^{(1)}$ now contains both entries, attention alone is a linear combination of value vectors once the weights are fixed. To favor the plural verb ``\texttt{sing}'' only when plural number and an adverb cue occur together (and not when a plural noun appears by itself at row $2$), we need a nonlinear interaction across coordinates within each row. We obtain these within-row interactions by applying a second layer normalization $\widetilde{\mathbf{U}} = \LN(\mathbf{U}^{(1)})$ followed row by row by the feedforward neural network $\NN$ in \eqref{eq:ffn}:
\[
  \widetilde{\mathbf{U}} = \LN(\mathbf{U}^{(1)}) \approx
  \begin{bmatrix}
    -0.26 & -0.87 & -0.56 &  1.69 \\
     1.21 &  0.76 & -1.12 & -0.85 \\
    -0.15 &  0.50 &  1.17 & -1.53
  \end{bmatrix}.
\]
We define the four ReLU hidden units of $\NN$ using $\bm{\Theta}_1, \bm{\Theta}_2 \in \R^{4 \times 4}$, bias vector $\bm{\alpha}_1 = (-4, -4, -1, -2)^\top$, and $\bm{\alpha}_2 = \mathbf{0}_4$:
\[
  \bm{\Theta}_1 =
  \begin{bmatrix}
    0 &  0 &  2 & 0 \\
    2 & -2 &  0 & 0 \\
    3 &  3 & -1 & 0 \\
    0 &  0 &  0 & 2
  \end{bmatrix},
  \qquad
  \bm{\Theta}_2 =
  \begin{bmatrix}
     0 &  2 &  2 & 0 \\
     0 & -2 &  2 & 0 \\
     2 &  0 & -2 & 0 \\
    -1 &  0 & -1 & 2
  \end{bmatrix}.
\]
From the four columns of $\bm{\Theta}_1$, we obtain four ReLU units on row $\tilde{\mathbf{u}}_i^\top$ of $\widetilde{\mathbf{U}}$:
\[
  \begin{aligned}
    f_{i,1} &= \max(0,\; 2\tilde{u}_{i,2} + 3\tilde{u}_{i,3} - 4), &\qquad
    f_{i,2} &= \max(0,\; -2\tilde{u}_{i,2} + 3\tilde{u}_{i,3} - 4), \\
    f_{i,3} &= \max(0,\; 2\tilde{u}_{i,1} - \tilde{u}_{i,3} - 1), &\qquad
    f_{i,4} &= \max(0,\; 2\tilde{u}_{i,4} - 2).
  \end{aligned}
\]
Here $f_{i,1}$ is positive only when plural number ($\tilde{u}_{i,2} > 0$) and the adverb cue ($\tilde{u}_{i,3} > 0$) are sufficiently large together, whereas $f_{i,2}$ is positive when singular number ($\tilde{u}_{i,2} < 0$) and the adverb cue occur together. Similarly, $f_{i,3}$ is positive on a row with a subject noun and no adverb cue, and $f_{i,4}$ is positive when coordinate $4$ is large, as on the initial $\BOS$ row.

We next evaluate the hidden activations $\mathbf{F}_{\mathrm{hid}} = \max(\mathbf{0},\; \widetilde{\mathbf{U}}\bm{\Theta}_1 + \mathbf{1}_3\bm{\alpha}_1^\top)$ and apply the second residual addition $\mathbf{X}^{(1)} = \mathbf{U}^{(1)} + \mathbf{F}_{\mathrm{hid}}\bm{\Theta}_2$:
{\small
\[
  \mathbf{F}_{\mathrm{hid}} \approx
  \begin{bmatrix}
    0.00 & 0.00 & 0.00 & 1.38 \\
    0.00 & 0.00 & 2.53 & 0.00 \\
    0.53 & 0.00 & 0.00 & 0.00
  \end{bmatrix},
  \quad
  \mathbf{X}^{(1)} = \mathbf{U}^{(1)} + \NN(\widetilde{\mathbf{U}}) \approx
  \begin{bmatrix}
    -1.38 & -1.15 & -1.96 &  6.50 \\
     6.05 &  0.62 & -6.01 & -0.73 \\
     0.00 &  2.18 &  3.33 & -2.37
  \end{bmatrix}.
\]
}%
Exactly one ReLU unit is nonzero in each row: $f_{1,4} \approx 1.38$ in row $1$ ($\BOS$), $f_{2,3} \approx 2.53$ in row $2$ ($\texttt{birds}$, where $\tilde{u}_{2,2} = 0.76 > 0$ but $\tilde{u}_{2,3} = -1.12$ leaves $f_{2,1} = 0$), and $f_{3,1} \approx 0.53$ in row $3$ (since $2(0.504) + 3(1.175) - 4 \approx 0.53 > 0$), which adds $1.06$ to coordinates $2$ and $3$ through row $1$ of $\bm{\Theta}_2$.

\subsection{Output Emission, Sequence Likelihood, and Subject Swap}

To map $\mathbf{X}^{(1)}$ to next-token distributions, we complete the embedding transformation via $\mathbf{H} = F_{\theta,3}(\mathbf{X}^{(0)}) = \LN(\mathbf{X}^{(1)})$ and multiply by the unembedding matrix $\bm{\Theta}_{\mathrm{u}} \in \R^{4 \times 6}$ to form the logits $\bm{\Lambda} = \mathbf{H}\bm{\Theta}_{\mathrm{u}}$:
{\small
\[
  \mathbf{H} = \LN(\mathbf{X}^{(1)}) \approx
  \begin{bmatrix}
    -0.54 & -0.48 & -0.71 &  1.73 \\
     1.41 &  0.15 & -1.40 & -0.17 \\
    -0.36 &  0.64 &  1.17 & -1.45
  \end{bmatrix},
  \quad
  \bm{\Theta}_{\mathrm{u}} =
  \begin{bmatrix}
    -1 & -1 & -1 &  2 & -1 & -1 \\
     0 &  0 &  0 &  0 & -2 &  2 \\
    -1 & -1 & -1 & -2 &  2 &  2 \\
    -2 &  2 &  2 & -1 & -1 & -1
  \end{bmatrix},
\]
}%
where the six columns of $\bm{\Theta}_{\mathrm{u}}$ correspond in order to $(\BOS, \texttt{bird}, \texttt{birds}, \texttt{often}, \texttt{sings}, \texttt{sing})$. Columns $5$ and $6$ ($\texttt{sings}$ and $\texttt{sing}$) both have $+2$ in coordinate $3$ (verb context) and opposite signs in coordinate $2$ (grammatical number). We apply rowwise softmax to $\bm{\Lambda} = \mathbf{H}\bm{\Theta}_{\mathrm{u}}$ to obtain $\mathbf{P} = \smaxrow(\bm{\Lambda}) = \Dec_{\theta,3}(\tilde{s})$:
\[
  \mathbf{P} = \Dec_{\theta,3}(\tilde{s}) \approx
  \begin{array}{l}
    \\[2pt]
    \scriptstyle i=1\;(\BOS) \\
    \scriptstyle i=2\;(\texttt{birds}) \\
    \scriptstyle i=3\;(\texttt{often})
  \end{array}
  \!\!\begin{bmatrix}
    \BOS & \texttt{bird} & \texttt{birds} & \texttt{often} & \texttt{sings} & \texttt{sing} \\[2pt]
    0.001 & 0.499 & 0.499 & 0.001 & 0.001 & 0.000 \\
    0.004 & 0.002 & 0.002 & 0.991 & 0.000 & 0.000 \\
    0.032 & 0.000 & 0.000 & 0.001 & 0.069 & \mathbf{0.898}
  \end{bmatrix},
\]
where entries printed as $0.000$ are positive numbers below $0.0005$. From the entries corresponding to the observed sequence $s = (\texttt{birds}, \texttt{often}, \texttt{sing})$, we multiply the three conditional probabilities as in \eqref{eq:ar_pmf} to obtain the sequence likelihood:
\[
  q_{\theta,3}(\texttt{birds},\; \texttt{often},\; \texttt{sing})
  = P_{1,\texttt{birds}} \cdot P_{2,\texttt{often}} \cdot P_{3,\texttt{sing}}
  \approx 0.499 \times 0.991 \times 0.898 = 0.444.
\]
For this single sequence ($n_{\mathrm{seq}} = 1$, $n = 3$), the average per-token negative log-likelihood \eqref{eq:nll} is $\widehat{\mathcal{L}}(\theta) = -\frac{1}{3}\log(0.444) \approx 0.271$, and the perplexity is $\exp(0.271) \approx 1.311$. By contrast, the ungrammatical sequence $(\texttt{birds}, \texttt{often}, \texttt{sings})$ receives joint probability $0.499 \times 0.991 \times 0.069 \approx 0.034$.

Now suppose we hold every parameter in $\theta$ fixed and replace ``\texttt{birds}'' with singular ``\texttt{bird}'' in the shifted input $\tilde{s}' = (\BOS, \texttt{bird}, \texttt{often})$. At row $3$, position $2$ ($\texttt{bird}$) receives Head~$1$ weight $a_{32}^{(1)} \approx 0.725$, and coordinate $2$ of $\mathbf{U}^{(1)}$ becomes $-2.16$. Inside $\NN$, we now have $f_{3,1} = 0$ and $f_{3,2} \approx 2.26$, and from the output emission we obtain
\[
  \Dec_{\theta,3}(\tilde{s}') \approx
  \begin{array}{l}
    \\[2pt]
    \scriptstyle i=1\;(\BOS) \\
    \scriptstyle i=2\;(\texttt{bird}) \\
    \scriptstyle i=3\;(\texttt{often})
  \end{array}
  \!\!\begin{bmatrix}
    \BOS & \texttt{bird} & \texttt{birds} & \texttt{often} & \texttt{sings} & \texttt{sing} \\[2pt]
    0.001 & 0.499 & 0.499 & 0.001 & 0.001 & 0.000 \\
    0.006 & 0.059 & 0.059 & 0.856 & 0.021 & 0.000 \\
    0.001 & 0.000 & 0.000 & 0.000 & \mathbf{0.991} & 0.007
  \end{bmatrix}.
\]
In row $3$, ``\texttt{sings}'' now has probability $0.991$, and under $q_{\theta,3}$ the sequence (\texttt{bird}, \texttt{often}, \texttt{sings}) has joint probability $0.499 \times 0.856 \times 0.991 \approx 0.423$.

\subsection{Generation, Masking, and Statistical Connections}

We can also check the remaining properties from the main text on this three-word example. First, row $1$ of $\Dec_{\theta,3}(\tilde{s})$ and row $1$ of $\Dec_{\theta,3}(\tilde{s}')$ are identical because only position $1$ is visible at row $1$ under $\Mc$. When we generate a sequence by ancestral sampling (Subsection~\ref{sec:generation}) starting from $\tilde{s}_1 = \BOS$, at step $t = 1$ we evaluate $\Dec_{\theta,1}((\BOS))$ to obtain $\mathbf{p}_1^\top \approx (0.001, 0.499, 0.499, 0.001, 0.001, 0.000)$. Suppose we draw $s_1 = \texttt{birds}$ and set $\tilde{s}_2 = \texttt{birds}$. At step $t = 2$, row $2$ of $\Dec_{\theta,2}((\BOS, \texttt{birds}))$ equals row $2$ of $\Dec_{\theta,3}(\tilde{s})$, where $\texttt{often}$ has probability $0.991$. If we draw $s_2 = \texttt{often}$ and set $\tilde{s}_3 = \texttt{often}$, row $3$ of $\Dec_{\theta,3}((\BOS, \texttt{birds}, \texttt{often}))$ equals row $3$ of $\Dec_{\theta,3}(\tilde{s})$, so at step $t = 3$ we draw ``\texttt{sing}'' with probability $0.898$.

We can also see what changes in an encoder-only model when we replace $\Mc$ with the unmasked matrix $\mathbf{M} = \mathbf{0}$ on $(\texttt{birds}, \texttt{often}, \texttt{sing})$. Without the causal mask, row $1$ ($\texttt{birds}$) is no longer restricted to position $1$, and its Head~$1$ weight vector becomes $(0.124, 0.511, 0.365)$ across all three words. If we also omit positional encodings by setting $\mathbf{X}_{\mathrm{pos},3} = \mathbf{0}$, when we permute the three input rows, the rows of $\mathbf{H}$ are permuted in the same order, as stated in \eqref{eq:equiv}.

Finally, the numbers connect directly to the two statistical perspectives in Section~\ref{sec:perspectives}. At row $3$, the Head~$1$ output has the Nadaraya--Watson form $\sum_{j=1}^3 a_{3j}^{(1)}\mathbf{v}_j^{(1)}$ over visible positions (Subsection~\ref{sec:kernel}), where $v_{j,2}^{(1)}$ carries the grammatical-number value and $\exp(\mathbf{q}_3^{(1)\top}\mathbf{k}_j^{(1)}/\sqrt{2})$ determines the similarity weights. Because weight $a_{32}^{(1)} = 0.635$ concentrates on position $2$, we also see the selection behavior of Subsection~\ref{sec:selection}, whereby the lag-$2$ subject is retrieved within a model of $|\theta| = 188$ scalar parameters ($128$ across the block and final normalization, $48$ in $\bm{\Theta}_{\mathrm{e}}$ and $\bm{\Theta}_{\mathrm{u}}$, and $12$ in $\mathbf{X}_{\mathrm{pos},3}$). At the same time, if we multiply $\bm{\Theta}_{\mathrm{q}}^{(1)}$ on the right by any invertible $2 \times 2$ matrix $\mathbf{G}$ and $\bm{\Theta}_{\mathrm{k}}^{(1)}$ by $\mathbf{G}^{-\top}$, their product stays unchanged. Every entry of $\mathbf{S}^{(1)}$, $\mathbf{A}^{(1)}$, and $\mathbf{P}$ therefore stays fixed as well, so individual projection parameters cannot be identified from the sequence probabilities.

\section{Derivations for the Selection Comparison}\label{supp:selection_proof}

In this section, we derive the single-head attention error \eqref{eq:selection_mse}, the multilayer perceptron lower bound \eqref{eq:mlp_selection_bound}, and the wide ReLU network approximation referenced in Subsection~\ref{sec:selection}.

\paragraph*{Single-Head Self-Attention Error.}
For $\mathbf{X} \in \R^{n \times d}$ ($d = d_0 + 2$) with rows $\mathbf{x}_j^\top = (\mathbf{c}_j^\top, \Ind(j = j^\star), 1)$ as in \eqref{eq:selection_rows}, set $d_{\mathrm{k}} = 1$, $d_{\mathrm{v}} = d_0$, and
\[
  \bm{\Theta}_{\mathrm{q}} =
  \begin{bmatrix}
    \mathbf{0}_{d_0} \\ 0 \\ 1
  \end{bmatrix} \in \R^{d \times 1},
  \qquad
  \bm{\Theta}_{\mathrm{k}} =
  \begin{bmatrix}
    \mathbf{0}_{d_0} \\ \kappa \\ 0
  \end{bmatrix} \in \R^{d \times 1},
  \qquad
  \bm{\Theta}_{\mathrm{v}} =
  \begin{bmatrix}
    \mathbf{I}_{d_0} \\ \mathbf{0}_{d_0}^\top \\ \mathbf{0}_{d_0}^\top
  \end{bmatrix} \in \R^{d \times d_0},
\]
which together contain $d + d + d d_0 = 2d + d(d - 2) = d^2$ scalar parameters. Multiplication on the right gives $q_i = \mathbf{x}_i^\top \bm{\Theta}_{\mathrm{q}} = 1$, $k_j = \mathbf{x}_j^\top \bm{\Theta}_{\mathrm{k}} = \kappa\,\Ind(j = j^\star)$, and $\mathbf{v}_j = \bm{\Theta}_{\mathrm{v}}^\top \mathbf{x}_j = \mathbf{c}_j$ for all $i, j \in [n]$. Because $d_{\mathrm{k}} = 1$ and $\mathbf{M} = \mathbf{0}$, row $i$ of $\mathbf{S} = \mathbf{Q}\mathbf{K}^\top / \sqrt{d_{\mathrm{k}}}$ has entry $\kappa$ at column $j^\star$ and $0$ elsewhere, so row $i$ of $\mathbf{A} = \smaxrow(\mathbf{S})$ has entry $e^{\kappa}/(e^{\kappa} + n - 1)$ at column $j^\star$ and $1/(e^{\kappa} + n - 1)$ at each $j \neq j^\star$. When we subtract $\mathbf{c}_{j^\star}$ from $\mathbf{z}_i = \sum_{j=1}^n a_{ij}\mathbf{c}_j$, we obtain
\[
  \mathbf{z}_i - \mathbf{c}_{j^\star}
  = \frac{-(n - 1)\mathbf{c}_{j^\star} + \sum_{j \neq j^\star} \mathbf{c}_j}{e^{\kappa} + n - 1}.
\]
Conditional on $j^\star$, the vectors $\mathbf{c}_1, \dots, \mathbf{c}_n$ are independent $\mathcal{N}(\mathbf{0}, \mathbf{I}_{d_0})$, so each of the $d_0$ coordinates in the numerator has conditional mean zero and conditional variance $(n - 1)^2 + (n - 1) = n(n - 1)$. Division by $(e^{\kappa} + n - 1)^2$ yields \eqref{eq:selection_mse}. To embed the same operation as a residual update on $\R^{n \times \tilde{d}}$ with $\tilde{d} = 2d_0 + 2$, we append $d_0$ zero entries to each row of $\mathbf{X}$ to form $\widetilde{\mathbf{X}}$, append $d_0$ zero rows to $\bm{\Theta}_{\mathrm{q}}, \bm{\Theta}_{\mathrm{k}}, \bm{\Theta}_{\mathrm{v}}$, and set $\bm{\Theta}_{\mathrm{o}} = [\mathbf{0}_{d_0 \times d},\; \mathbf{I}_{d_0}] \in \R^{d_0 \times \tilde{d}}$. The last $d_0$ coordinates of row $i$ of $\widetilde{\mathbf{X}} + \satt_{\mathbf{0}}(\widetilde{\mathbf{X}})$ then equal $\mathbf{z}_i$, using $2\tilde{d} + 2\tilde{d}d_0 = 4(d_0 + 1)^2$ parameters.

\paragraph*{Multilayer Perceptron Lower Bound.}
We stack $\mathbf{c} = (\mathbf{c}_1^\top, \dots, \mathbf{c}_n^\top)^\top \sim \mathcal{N}(\mathbf{0}, \mathbf{I}_{n d_0})$, and let $\mathbf{B} \in \R^{n d_0 \times d_{\mathrm{mlp}}}$ denote the submatrix of $\bm{\Theta}_{\mathrm{mlp}} \in \R^{n d \times d_{\mathrm{mlp}}}$ consisting of the rows paired with $\mathbf{c}$ in $\mathrm{vec}(\mathbf{X})$. Because the remaining $2n$ entries of $\mathrm{vec}(\mathbf{X})$ depend only on $j^\star$, we can write $\bm{\Theta}_{\mathrm{mlp}}^\top \mathrm{vec}(\mathbf{X}) = \mathbf{B}^\top \mathbf{c} + \mathbf{m}(j^\star)$ for a deterministic function $\mathbf{m}$ of $j^\star$. Any predictor $f(\mathbf{X}) = g\bigl(\bm{\Theta}_{\mathrm{mlp}}^\top \mathrm{vec}(\mathbf{X})\bigr)$ is therefore a measurable function of $(\mathbf{B}^\top \mathbf{c}, j^\star)$, so its mean squared error is bounded below by that of the conditional mean $\E[\mathbf{c}_{j^\star} \mid \mathbf{B}^\top \mathbf{c}, j^\star]$:
\[
  \E\bigl[\|f(\mathbf{X}) - \mathbf{c}_{j^\star}\|_2^2\bigr]
  \ge \E\Bigl[\bigl\|\mathbf{c}_{j^\star} - \E[\mathbf{c}_{j^\star} \mid \mathbf{B}^\top \mathbf{c}, j^\star]\bigr\|_2^2\Bigr]
  = \E\Bigl[\mathrm{tr}\,\mathrm{Cov}\bigl(\mathbf{c}_{j^\star} \mid \mathbf{B}^\top \mathbf{c}, j^\star\bigr)\Bigr].
\]
Because $\mathbf{c} \sim \mathcal{N}(\mathbf{0}, \mathbf{I}_{n d_0})$ is independent of $j^\star$, the conditional distribution of $\mathbf{c}$ given $(\mathbf{B}^\top \mathbf{c}, j^\star = j)$ equals its conditional distribution given $\mathbf{B}^\top \mathbf{c}$. With $\mathbf{P}_{\mathrm{col}(\mathbf{B})} \in \R^{n d_0 \times n d_0}$ denoting orthogonal projection onto the column space of $\mathbf{B}$, standard normal projection gives $\mathrm{Cov}(\mathbf{c} \mid \mathbf{B}^\top \mathbf{c}) = \mathbf{I}_{n d_0} - \mathbf{P}_{\mathrm{col}(\mathbf{B})}$, whose trace equals $n d_0 - \mathrm{rank}(\mathbf{B}) \ge n d_0 - d_{\mathrm{mlp}}$. Because $j^\star$ is uniform on $[n]$ and $\mathrm{Cov}(\mathbf{c}_1 \mid \mathbf{B}^\top \mathbf{c}), \dots, \mathrm{Cov}(\mathbf{c}_n \mid \mathbf{B}^\top \mathbf{c})$ are the $n$ diagonal $d_0 \times d_0$ blocks of $\mathrm{Cov}(\mathbf{c} \mid \mathbf{B}^\top \mathbf{c})$, we obtain
\[
  \E\bigl[\|f(\mathbf{X}) - \mathbf{c}_{j^\star}\|_2^2\bigr]
  \ge \frac{1}{n}\sum_{j=1}^n \mathrm{tr}\,\mathrm{Cov}\bigl(\mathbf{c}_j \mid \mathbf{B}^\top \mathbf{c}\bigr)
  = \frac{n d_0 - \mathrm{rank}(\mathbf{B})}{n}
  \ge d_0 - \frac{d_{\mathrm{mlp}}}{n},
\]
and division by $d_0$ yields \eqref{eq:mlp_selection_bound}.

\paragraph*{Approximation by a Wide ReLU Network.}
We fix a threshold $c_{\max} > 0$ and let $\sigma(t) = \max(0, t)$. With $d_{\mathrm{mlp}} = 2 n d_0$, we define for each $j \in [n]$ and $r \in [d_0]$ the two first-layer ReLU units
\[
  u_{j,r}^+(\mathbf{X}) = \sigma\!\bigl(c_{j,r} + c_{\max}\Ind(j = j^\star) - c_{\max}\bigr),
  \qquad
  u_{j,r}^-(\mathbf{X}) = \sigma\!\bigl(-c_{j,r} + c_{\max}\Ind(j = j^\star) - c_{\max}\bigr),
\]
and set coordinate $r$ of the output to $f_r(\mathbf{X}) = \sum_{j=1}^n \bigl(u_{j,r}^+(\mathbf{X}) - u_{j,r}^-(\mathbf{X})\bigr)$. At $j = j^\star$, the shift $c_{\max}\Ind(j = j^\star) - c_{\max}$ equals zero, so $u_{j^\star, r}^+(\mathbf{X}) - u_{j^\star, r}^-(\mathbf{X}) = \sigma(c_{j^\star, r}) - \sigma(-c_{j^\star, r}) = c_{j^\star, r}$. At every $j \neq j^\star$, we have $|u_{j,r}^+(\mathbf{X}) - u_{j,r}^-(\mathbf{X})| = \sigma(|c_{j,r}| - c_{\max}) \le |c_{j,r}|\,\Ind(|c_{j,r}| > c_{\max})$. By Cauchy--Schwarz across the $n - 1$ unmarked rows, $(f_r(\mathbf{X}) - c_{j^\star, r})^2 \le (n - 1)\sum_{j \neq j^\star} c_{j,r}^2 \Ind(|c_{j,r}| > c_{\max})$, so $\mathrm{MSE}(f) \le (n - 1)^2\,\E\bigl[Z^2\,\Ind(|Z| > c_{\max})\bigr]$ for $Z \sim \mathcal{N}(0, 1)$, which converges to zero as $c_{\max} \to \infty$.

\end{document}